\documentclass[10pt,twocolumn,letterpaper]{article}
\PassOptionsToPackage{table}{xcolor}
\usepackage{cvpr}
\usepackage{multirow,makecell}
\definecolor{cvprblue}{rgb}{0.21,0.49,0.74}
\usepackage[pagebackref,breaklinks,colorlinks,allcolors=cvprblue]{hyperref}

\newenvironment{IEEEkeywords}{\par\noindent\textbf{Keywords.}\ }{\par}

\definecolor{figsingle}{HTML}{C1ACD3}
\definecolor{figdual}{HTML}{D5CDDF}
\definecolor{figtriple}{HTML}{E4E2EE}
\newcommand{\hly}[2]{{%
		\setlength{\fboxsep}{1.2pt}%
		\smash{\colorbox{#1}{#2}}%
}}
\begin{document}
	
	\title{Rethinking Mapping Conflicts in \\
		Joint Low-Light Image Enhancement and Deblurring}
\author{
  Ruxue Li \qquad Hansen Feng \qquad Lizhi Wang\\
  School of Artificial Intelligence, Beijing Normal University\\[1pt]
  {\ttfamily\small liruxue@mail.bnu.edu.cn \quad fenghansen@bnu.edu.cn \quad wanglizhi@bnu.edu.cn}
}

	\makeatletter
	\g@addto@macro\@maketitle{%
		\begin{minipage}{\textwidth}
			\centering
			\vspace{-12pt}
			\captionsetup{type=figure}
			\includegraphics[width=\linewidth,trim=0 0 0 20pt, clip]{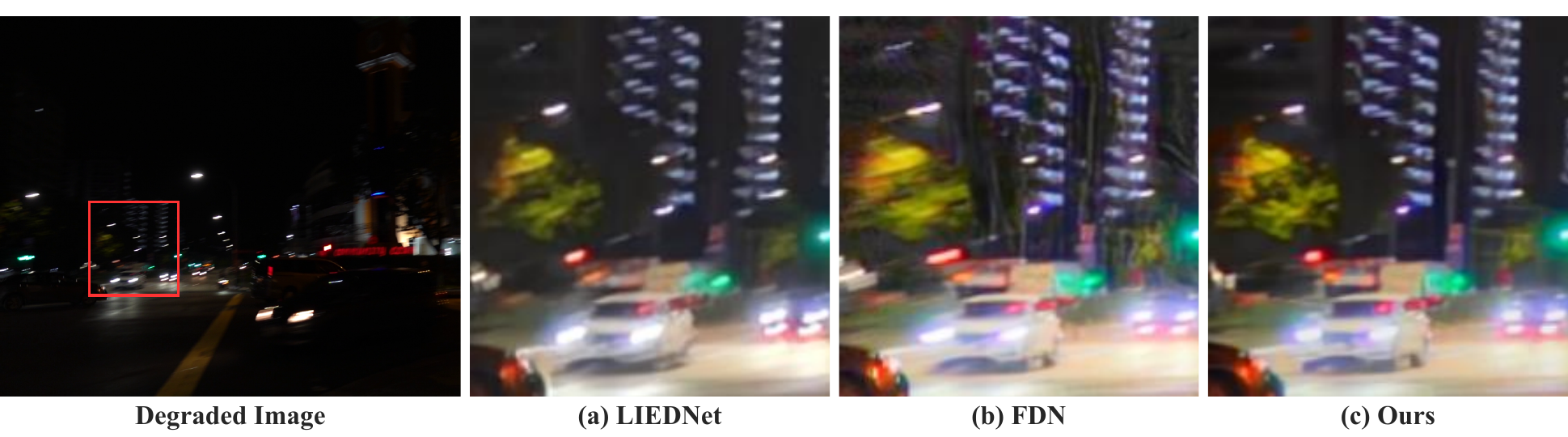}
			\vspace{-18pt}
			\caption{Visual comparison of restoration results with different decoupling approaches on Real-LOL-Blur. \textbf{(Best viewed with zoom-in)}}
			\label{fig:Indicators-Visuals}
		\end{minipage}\par
		\vspace{18pt}
	}
	\makeatother
	\maketitle
	
	\begin{abstract}
		\setlength{\baselineskip}{11.25pt}%
		Joint low-light image enhancement and deblurring remains challenging in dynamic scenes due to an inherent exposure trade-off: longer exposures improve the signal-to-noise ratio but introduce motion blur, whereas shorter exposures reduce blur but leave significant noise. These degradations place competing demands on joint restoration. Yet existing methods rarely consider potential conflicts in their learned restoration mappings. We rethink this task from the perspective of mapping conflicts: inter-task conflicts between noise suppression and structural reconstruction, and intra-task conflicts arising from multiple plausible luminance targets without explicit conditioning. To alleviate these conflicts, we propose the Dual-Prior Guided Network (DPG-Net), which incorporates structural and illumination priors. Specifically, the Structure Guidance Module (SGM) extracts and refines illumination-robust multi-scale structural priors to guide structural reconstruction via cross-attention, thereby alleviating inter-task conflicts. The Illumination Guidance Module (IGM) constructs a spatially varying illumination prior from the target luminance and input luminance map, explicitly conditioning restoration to enable controllable brightness adjustment while alleviating intra-task conflicts. Experiments on synthetic benchmarks and real-world low-light scenes demonstrate competitive quantitative and perceptual performance.
		\par
	\end{abstract}
	\vspace{-12pt}
	\begin{IEEEkeywords}
		Multiple degradations, low-light image enhancement, image deblurring, mapping conflicts.
	\end{IEEEkeywords}
	
	\section{Introduction}\label{sec:Introduction}
	Capturing a clear image of a dynamic scene in low light remains a challenge in mobile photography~\cite{TOG16/HDR+,TOG19/HDR+2,TOG19/HDR+3,ECCV20/PMRID}. Longer exposures collect more photons and improve the signal-to-noise ratio, but camera shake or subject motion can blur the image during exposure~\cite{CVPR18/SIDD,TMM22/RMD,TPAMI23/PMN,TCSVT25/RViDeformer}. Shorter exposures limit motion blur but yield weaker signals, and subsequent brightening makes noise more pronounced~\cite{CVPR18/SID,wei2021physics,CVPR20/CRVD,ACMMM22/PMN,PNNP,aim2025_video,TPAMI26/YOND}. Thus, a single handheld photograph can be underexposed, noisy, and blurred. Joint low-light image enhancement and deblurring aims to recover a well-exposed, clean, and clear image from the original shot~\cite{zhou2022lednet}, breathing new life into moments that can never be captured again.
	
	Compound degradations interact during restoration. Brightening can amplify noise along with faint edges~\cite{zhang2021beyond}, while denoising can weaken structural cues needed for deblurring~\cite{yuan2007image}. Existing approaches tackle this coupling through different designs. Some learn a unified restoration mapping without explicit decoupling~\cite{liu2025liednet}, as shown in Fig.~\ref{fig:Indicators-Visuals}(a). Others explicitly decouple illumination- and detail-related representations through spatial- and frequency-domain processing~\cite{tu2025fourier,feijoo2025darkir}, as shown in Fig.~\ref{fig:Indicators-Visuals}(b). Nevertheless, these examples also show that luminance correction can coexist with residual blur or artifacts in fine structures. This motivates us to rethink how distinct restoration demands interact within the learned mapping.
	
	In restoration mapping, we distinguish {inter-task mapping conflicts} from {intra-task mapping conflicts}. Inter-task mapping conflicts concern competing demands on shared representations~\cite{chen2018gradnorm,yu2020gradient}. 
	Denoising suppresses noise, whereas deblurring reconstructs weak structures that may occupy overlapping spatial-frequency bands. Noise suppression can therefore weaken cues needed for structural reconstruction. 
	Consistent with this concern, our controlled experiments show greater detail loss when noise is combined with blur rather than darkening, even when blur and darkening yield similar reconstruction errors in isolation. 
	Intra-task mapping conflicts concern the luminance target within enhancement: the same scene admits multiple plausible brightness renderings~\cite{zhang2021beyond}, and a paired reference specifies only one of them. Without an explicit target, the network must infer the desired luminance along with the restored image content. This one-to-many mapping makes the luminance target underdetermined, potentially leading to inconsistent luminance restoration.
	
	To alleviate these conflicts, we propose the Dual-Prior Guided Network (DPG-Net) for conflict-aware decoupling, as shown in Fig.~\ref{fig:Indicators-Visuals}(c). Structural guidance and illumination conditioning are modeled separately, while the restoration mapping is learned jointly within a shared backbone. DPG-Net comprises a Structure Guidance Module (SGM) and an Illumination Guidance Module (IGM), which provide dedicated support for structural reconstruction and explicit conditioning on target luminance, respectively.
	
	Specifically, SGM extracts illumination-robust, multi-scale structural priors from the input and refines them through a dedicated feature-learning branch. The branch injects these priors into the decoder via cross-attention, providing explicit support for structural reconstruction and helping alleviate inter-task mapping conflicts. IGM combines the target luminance with the input luminance map to construct a spatially varying illumination prior for the encoder. This conditions the restoration mapping on the target luminance, reducing intra-task mapping conflicts while enabling controllable brightness adjustment. At inference, the target luminance can be estimated by a prediction module or specified by the user.
	
	Extensive experiments on synthetic benchmark datasets and real-world low-light imaging scenarios demonstrate the effectiveness of DPG-Net. Our method achieves competitive quantitative results and produces visually clear restorations on both datasets.
	
	Our main contributions are summarized as follows:
	
	\begin{itemize}[leftmargin=1.25em]
		\item We rethink joint low-light image enhancement and deblurring through inter-task mapping conflicts and intra-task mapping conflicts, and propose DPG-Net, a dual-prior framework for conflict-aware decoupling.
		
		\item We propose SGM, which uses illumination-robust structural priors to guide structural reconstruction and alleviate inter-task mapping conflicts.
		
		\item We propose IGM, which conditions restoration on the target luminance to enable controllable brightness adjustment and alleviate intra-task mapping conflicts.
		
		\item We achieve competitive performance and practical value of the proposed method on both synthetic benchmark datasets and real-world low-light imaging scenarios.
	\end{itemize}
	
	\section{Related Work}\label{sec:RelatedWorks}
	\subsection{Low-Light Image Enhancement}\label{Low-Light Image Enhancement}
	
	Low-light image enhancement aims to improve visibility and contrast in poorly lit scenes~\cite{cui2022you,wu2023learning,jiang2021enlightengan,guo2020zero,li2021learning}.
	Early approaches used histogram equalization~\cite{pizer1987adaptive} to improve contrast or adjusted illumination via Retinex decomposition~\cite{xu2020star,hao2020low}.
	RetinexNet~\cite{wei2018deep} and KinD++~\cite{zhang2021beyond} built on the latter idea by learning to separate reflectance and illumination from paired low- and normal-light images.
	Retinexformer~\cite{cai2023retinexformer} uses illumination estimates to guide attention across differently lit regions, while FourLLIE~\cite{wang2023fourllie} adjusts Fourier amplitudes to brighten the image.
	
	\subsection{Image Deblurring}\label{Image Deblurring}
	Image deblurring aims to recover sharp details lost to camera shake or object motion.
	Classical methods constrained this inverse problem with hand-crafted image gradient priors~\cite{krishnan2009fast}.
	Learning-based methods often restore details across scales or stages~\cite{nah2017deep,tao2018scale}.
	MPRNet~\cite{zamir2021multi} progressively refines predictions, while MIMO-UNet~\cite{cho2021rethinking} integrates multi-scale inputs and outputs within one U-Net.
	FFTformer~\cite{kong2023efficient} estimates attention via element-wise products in the Fourier domain.
	General-purpose restoration models also support deblurring, including Restormer~\cite{zamir2022restormer} with cross-channel self-attention and NAFNet~\cite{chen2022simple} with multiplicative gating in convolutional blocks.
	
	\begin{figure*}[t!]
		\centering
		\includegraphics[width=1.00\textwidth]{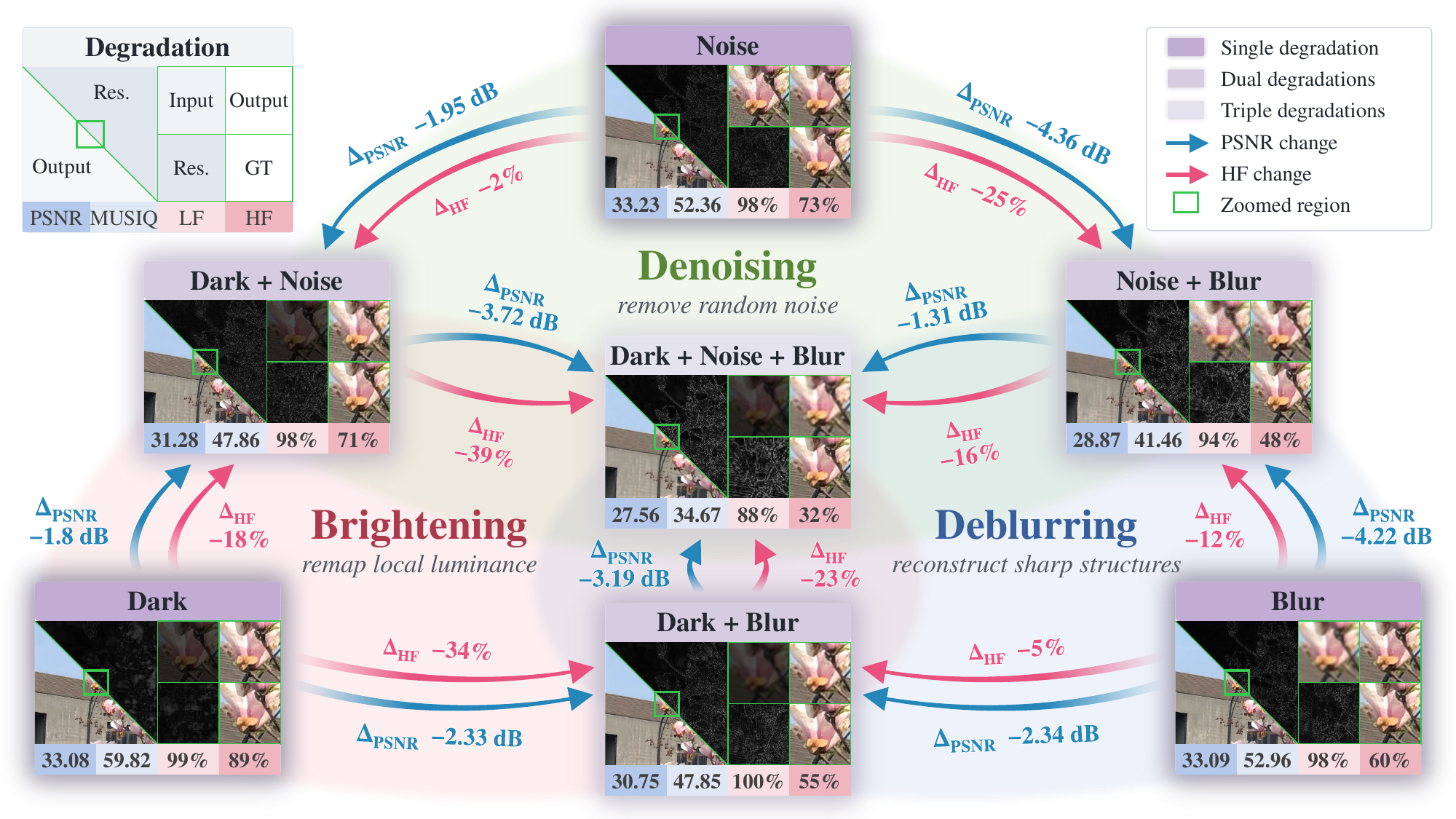}
		\caption{Restoration imbalance under compound degradations. \textbf{Header colors} distinguish \hly{figsingle}{single}, \hly{figdual}{dual}, and \hly{figtriple}{triple} degradations. \textbf{Background regions} represent the restoration tasks. Cards show outputs and their residuals (Res.) relative to the ground truth (GT). \textbf{Green boxes} mark zoomed regions; the card layout is shown at upper left. \textbf{PSNR} measures pixel-level fidelity; \textbf{MUSIQ} assesses perceptual quality without a reference. \textbf{LF and HF} denote low- and high-frequency amplitudes normalized by the corresponding GT amplitudes. \textbf{Blue and pink arrows} report $\boldsymbol{\Delta}_{\mathrm{PSNR}}$ and $\boldsymbol{\Delta}_{\mathrm{HF}}$, respectively, between settings differing by one degradation. Both are computed as destination minus source; HF differences are in percentage points. \textbf{(Best viewed with zoom-in)}}
		\label{fig:3}
	\end{figure*}
	
	\subsection{Joint LLIE and Deblurring}\label{Joint LLIE and Deblurring}
	Early attempts at low-light deblurring relied on cascaded pipelines, which suffered from severe error accumulation. 
	To address this, Zhou et al.~\cite{zhou2022lednet} introduced the paired LOL-Blur dataset and proposed LEDNet to jointly restore brightness and sharpness.
	LIEDNet~\cite{liu2025liednet} uses a Mamba-based module to capture global context.
	DarkIR~\cite{feijoo2025darkir} enhances illumination in the Fourier domain and handles blur in the spatial domain.
	FDN~\cite{tu2025fourier} uses a frequency-domain decoupling strategy, exploiting amplitude variations for low-light image enhancement and phase correlations for deblurring.
	
	\section{Method}\label{Methods}
	
	\subsection{Motivation}\label{Motivation}
	
	Joint low-light image enhancement and deblurring requires a network to remap local luminance, remove random noise, and reconstruct sharp structures. Noise suppression and structural reconstruction place different demands on high-frequency components and may therefore conflict within a shared restoration mapping. In practice, we observe that the restored images often remain blurred despite improved brightness and substantially reduced noise.
	
	Inspired by previous interpretability studies~\cite{DIP,CEM,NSO,f-principle1,f-principle2}, we conduct three sets of toy experiments to examine this imbalance as shown in Fig.~\ref{fig:3}. We apply low-light, noise, and blur degradations to the same clean reference image, individually, in pairs, and together, yielding seven settings. All settings use the same lightweight five-level U-Net architecture with 32 base channels. We train each network independently to convergence using the same optimization configuration. We deliberately calibrate the degradation parameters so that the three single-degradation outputs achieve closely matched PSNR values, providing a fair starting point in terms of overall restoration error. We assess restoration performance using visual comparisons, PSNR, MUSIQ~\cite{ke2021musiq}, and normalized low-frequency (LF) and high-frequency (HF) amplitudes. We use $\Delta_{\mathrm{PSNR}}$ as an indirect indicator of the additional restoration difficulty introduced by each degradation.
	
	\begin{figure*}[t!]
		\centering
		\includegraphics[width=\textwidth]{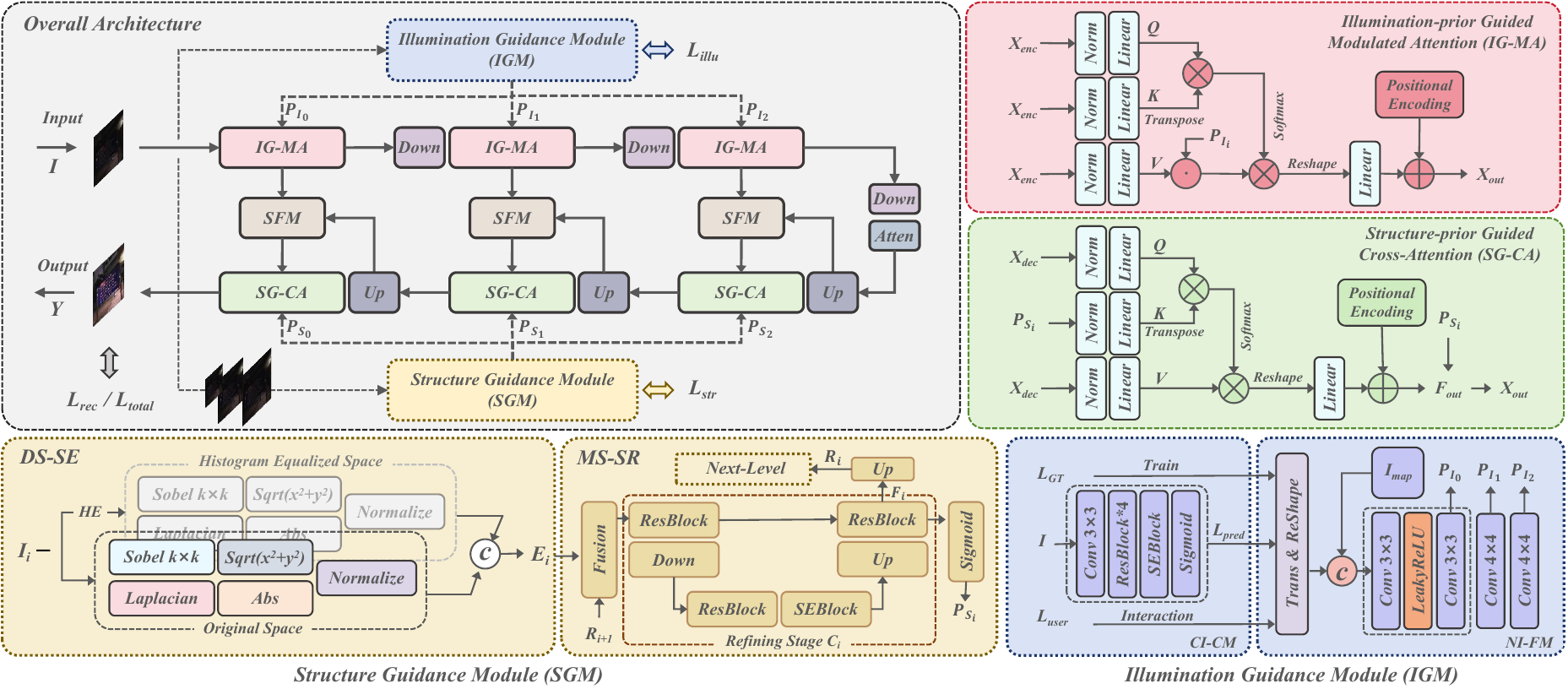}
		\caption{Overview of the proposed DPG-Net. The SGM extracts and refines multi-scale structural priors to guide the decoder via SG-CA. IGM constructs illumination priors to modulate encoder features via IG-MA. The SFM integrates feature representations from both deep and shallow layers.}
		\label{fig:framework}
	\end{figure*}
	
	The \hly{figsingle}{single-degradation} results for ``Dark", ``Noise", and ``Blur" have closely matched PSNR values but preserve structural details to different degrees. ``Dark" retains relatively clear structures after luminance adjustment, whereas more structural details are missing in ``Noise" and ``Blur". This loss is most pronounced in ``Blur", which also has the lowest normalized HF amplitude.
	
	In the \hly{figdual}{dual-degradation} results, ``Dark+Noise" shows a smaller PSNR drop than ``Noise+Blur" when both are compared with ``Noise". With ``Blur" as the baseline, ``Dark+Blur" likewise shows a smaller drop than ``Noise+Blur". These comparisons indicate that low-frequency luminance adjustment is comparatively easy to learn. Among these settings, ``Noise+Blur" has the lowest normalized HF amplitude and retains pronounced blur despite noise suppression.
	
	The \hly{figtriple}{triple-degradation} result for ``Dark+Noise+Blur" has lower PSNR and normalized HF amplitude than all three dual-degradation results. The drops are smallest relative to ``Noise+Blur" ($\Delta_{\mathrm{PSNR}}$=-1.31 dB and $\Delta_{\mathrm{HF}}$=-16$\%$) and largest relative to ``Dark+Noise". Together with the pronounced residual blur, this contrast indicates that structural reconstruction remains particularly challenging in joint restoration.
	
	These observations motivate us to rebalance the learning priorities of different restoration mappings and provide more direct guidance for structural reconstruction. Meanwhile, the one-to-many nature of illumination mapping calls for an explicit illumination prior to disambiguate the target brightness. To this end, we propose the Dual-Prior Guided Network (DPG-Net) with conflict-aware decoupling.
	
	\subsection{Overall Architecture}\label{Overall}
	
	The architecture of DPG-Net is depicted in Fig.~\ref{fig:framework}. Its conflict-aware decoupling uses two priors to guide a shared restoration backbone. From the input $I$, SGM constructs multi-scale structural priors $P_{struct}=\{P_{S_i}\}_{i=0}^2$ and IGM generates spatially adaptive illumination priors $P_{illu}=\{P_{I_i}\}_{i=0}^2$. During encoding, Illumination-prior Guided Modulated Attention (IG-MA)~\cite{wang2018recovering} injects $P_{illu}$ into the intermediate features. During decoding, the Spatial Fusion Module (SFM) fuses encoder and decoder features across layers. Structure-prior Guided Cross-Attention (SG-CA)~\cite{vaswani2017attention} then uses $P_{struct}$ to guide the reconstruction of high-frequency structural details.
	
	\subsection{Structure Guidance Module (SGM)}\label{Structure Guidance Module (SGM)}
	
	To alleviate inter-task mapping conflicts, SGM builds an image pyramid from the input image and extracts structural priors at each scale. A dedicated feature-learning branch then refines these priors, which are injected into the decoder via cross-attention to provide more complete and accurate guidance for high-frequency structural reconstruction.
	
	\vspace{0.5em}\noindent\textbf{Dual-Space Structure Extraction (DS-SE).}
	At each pyramid level, DS-SE extracts complementary structural cues from the Original Space and Histogram Equalized Space. Histogram equalization (HE) makes low-contrast edges that are difficult to discern in the original image more visible. Specifically, Sobel filters with kernel sizes of $3$, $5$, and $7$, together with a Laplacian filter, are applied in both spaces to capture structural details at different scales. The resulting responses are normalized and concatenated along the channel dimension to form $E_i$.
	
	\vspace{0.5em}\noindent\textbf{Multi-scale Structure Refinement (MS-SR).}
	To refine the structural cues extracted by DS-SE while suppressing noise interference, MS-SR employs three dedicated refinement networks $\mathcal{C}_i$ with asymmetric complexity~\cite{tao2018scale} in a coarse-to-fine manner. Starting from the coarsest scale with $F_2=\mathcal{C}_2(E_2)$, each subsequent stage incorporates structural information $R_{i+1}=\mathrm{Up}(F_{i+1})$ from the preceding coarser scale to progressively refine local details. Specifically, a spatial confidence gate adaptively modulates the upsampled coarse-scale features before fusion with $E_i$, suppressing unreliable structural responses. The fused features are further refined by the corresponding refinement stage $\mathcal{C}_i$ to obtain $F_i$, yielding the structural prior $P_{S_i}=\mathrm{Sigmoid}(F_i)$ at each scale.

	\vspace{0.5em}\noindent\textbf{Structure-prior Guided Cross-Attention (SG-CA).}
	To effectively leverage the structural priors during decoding, SG-CA uses $P_{S_i}$ to guide the decoder feature $X_{dec}$ in reconstructing high-frequency structural details. Linear projections generate queries $Q=\mathcal{W}_qX_{dec}$ and values $V=\mathcal{W}_vX_{dec}$ from $X_{dec}$, while keys $K=\mathcal{W}_kP_{S_i}$ are generated from the structural prior. The attention weights $\mathbf{A}_s$ are obtained by applying softmax to the dot-product similarity between $Q$ and $K$. The output is formulated as:
	\begin{equation}
		X_{out}=\text{Proj}(\text{Reshape}(\mathbf{A}_sV))+\text{Pos}(V)+P_{S_i}.
	\end{equation}
	Here, $\text{Proj}$ and $\text{Pos}$ denote output projection and positional encoding, respectively. By combining attention-based guidance with explicit structural supplementation, SG-CA provides explicit guidance for structural reconstruction during decoding.

	\subsection{Illumination Guidance Module (IGM)}\label{Illumination Guidance Module (IGM)}
	
	To alleviate intra-task mapping conflicts, IGM combines the target luminance with the input luminance map to construct spatially adaptive illumination priors. These priors are then used to modulate encoder features through illumination-prior-guided modulated attention, providing explicit illumination conditioning while supporting controllable brightness adjustment.
	
	\vspace{0.5em}\noindent\textbf{Controllable Illumination Conditioning Module (CI-CM).}
	CI-CM defines the target luminance condition $L$. During training, $L$ is set to the mean luminance $L_{GT}$ of the reference image. At inference, a lightweight residual regressor~\cite{he2016deep,hu2018squeeze} predicts $L=\mathrm{Sigmoid}(\mathcal{F}_{reg}(I))$, which can also be specified or adjusted by the user without changing model parameters.

	\vspace{0.5em}\noindent\textbf{Non-linear Illumination Feature Mapping (NI-FM).}
	To encode the target luminance condition into a spatially adaptive prior, NI-FM combines the input luminance map $I_{map}$ with the illumination gain $S_{light}=L/(\mu(I)+\epsilon)$, where $\mu(I)$ denotes the mean intensity of the input image:
	\begin{equation}
		P_{I_0}=\text{Conv}\bigl([I_{map},\text{Reshape}(S_{light})]\bigr).
	\end{equation}
	Here, $[\cdot,\cdot]$ denotes channel concatenation, and $\text{Conv}$ consists of two $3\times3$ convolutional layers with a LeakyReLU in between. The resulting prior $P_{I_0}$ is downsampled to obtain multi-scale illumination priors $P_{I_1}$ and $P_{I_2}$.

	\vspace{0.5em}\noindent\textbf{Illumination-prior Guided Modulated Attention (IG-MA).}
	At each encoder scale $i$, IG-MA modulates the value features with the corresponding illumination prior $P_{I_i}$ before attention aggregation. Linear projections generate queries $Q=\mathcal{W}_qX_{enc}$, keys $K=\mathcal{W}_kX_{enc}$, and values $V=\mathcal{W}_vX_{enc}$ from the encoder feature $X_{enc}$. The attention weights $\mathbf{A}_e$ follow the same normalized, scaled dot-product formulation as in SG-CA. The output is formulated as:
	\begin{equation}
		\text{IG-MA}=\text{Proj}\bigl(\mathbf{A}_e(V\odot P_{I_i})\bigr)+\text{Pos}(V).
	\end{equation}
	Here, $\text{Proj}$ and $\text{Pos}$ denote output projection and positional encoding, respectively, and $\odot$ denotes element-wise multiplication. This modulation provides spatially adaptive illumination conditioning for encoder feature aggregation.
	
	\subsection{Loss Functions and Training Strategy}\label{Loss Functions and Training Strategy}
	
	The reconstruction loss $\mathcal{L}_{rec}$ combines a pixel-wise $L_1$ loss with a perceptual loss computed between features extracted from the restored and reference images using a pre-trained VGG-19 network. The perceptual loss is weighted by $0.05$.
	
	For structural supervision, target maps are extracted from the reference image using the original-image branch of DS-SE. At each scale $i$, $\mathcal{L}_{ssim}^i$ measures the SSIM loss between the predicted and target structural maps. The composite loss $\mathcal{L}_{comp}^i$ combines a weighted structural error with $0.5$ times the Dice loss. The weighting scheme assigns higher weights to true edges and penalizes spurious responses in background regions. The structural refinement loss is defined as:
	\begin{equation}
		\mathcal{L}_{str}=\sum_{i=0}^{2}\omega_i
		\bigl(\mathcal{L}_{ssim}^i+0.5\,\mathcal{L}_{comp}^i\bigr),
	\end{equation}
	where the scale weights are set to $\omega=(1,0.6,0.3)$.
	
	We adopt a staged training strategy. CI-CM and MS-SR are first pre-trained independently, using mean squared error with $L_{GT}$ as the target and $\mathcal{L}_{str}$, respectively. The pre-trained CI-CM regressor is used to predict the target luminance at inference, while the pre-trained MS-SR parameters initialize joint training. Initially, MS-SR is frozen, and the restoration backbone is optimized using $\mathcal{L}_{rec}$. Subsequently, MS-SR is unfrozen and jointly optimized with the backbone using the sum of the reconstruction loss $\mathcal{L}_{rec}$ and the structural refinement loss $\mathcal{L}_{str}$.

	\begin{table*}[t!]
		\centering
		\footnotesize
		\setlength{\tabcolsep}{1.5pt}
		\renewcommand{\arraystretch}{1.12}
		\caption{Quantitative comparison on the synthetic LOL-Blur and real-world Real-LOL-Blur datasets. The best and second-best results are highlighted in red and blue, respectively. Gray shading indicates our method.}
		\label{tab:main}
		\newcommand{\mainmetricwidth}{\dimexpr(\textwidth-0.355\textwidth-20\tabcolsep)/9\relax}
		\begin{tabular*}{\textwidth}{@{}>{\centering\arraybackslash}p{0.105\textwidth}p{0.25\textwidth}*{9}{>{\centering\arraybackslash}p{\mainmetricwidth}}@{}}
			\toprule
			\multirow{2.5}{*}{Category} & \multirow{2.5}{*}{Method} & \multicolumn{6}{c}{LOL-Blur~\cite{zhou2022lednet}} & \multicolumn{3}{c}{Real-LOL-Blur~\cite{zhou2022lednet}} \\
			\cmidrule(lr){3-8} \cmidrule(lr){9-11}
			& & PSNR$\uparrow$ & SSIM$\uparrow$ & LPIPS$\downarrow$ & MUSIQ$\uparrow$ & NRQM$\uparrow$ & NIQE$\downarrow$ & MUSIQ$\uparrow$ & NRQM$\uparrow$ & NIQE$\downarrow$ \\
			\midrule
			\multirow{8}{*}{\makecell[c]{Cascaded\\methods}} & Retinexformer $\rightarrow$ MIMO-UNet~\cite{cai2023retinexformer,cho2021rethinking} & 20.99 & 0.6760 & 0.4149 & 40.26 & 5.344 & 5.829 & 34.32 & 5.149 & 4.678 \\
			& Retinexformer $\rightarrow$ FFTformer~\cite{cai2023retinexformer,kong2023efficient} & 20.57 & 0.6696 & 0.4456 & 36.84 & 5.486 & 5.618 & 31.66 & 5.425 & 4.429 \\
			& FourLLIE $\rightarrow$ MIMO-UNet~\cite{wang2023fourllie,cho2021rethinking} & 21.88 & 0.7072 & 0.3788 & 42.11 & 5.469 & 6.007 & 36.27 & 5.157 & 4.786 \\
			& FourLLIE $\rightarrow$ FFTformer~\cite{wang2023fourllie,kong2023efficient} & 21.52 & 0.7014 & 0.3921 & 40.43 & 5.415 & 5.777 & 34.28 & 5.295 & 4.638 \\
			& MIMO-UNet $\rightarrow$ Retinexformer~\cite{cho2021rethinking,cai2023retinexformer} & 20.93 & 0.6863 & 0.4152 & 38.15 & 5.353 & 5.713 & 33.10 & 5.958 & 4.315 \\
			& MIMO-UNet $\rightarrow$ FourLLIE~\cite{cho2021rethinking,wang2023fourllie} & 21.94 & 0.7118 & 0.3881 & 40.20 & 5.210 & 6.099 & 35.81 & 5.565 & 4.583 \\
			& FFTformer $\rightarrow$ Retinexformer~\cite{kong2023efficient,cai2023retinexformer} & 20.96 & 0.6858 & 0.4234 & 37.82 & 5.321 & 5.367 & 35.00 & 6.164 & 4.371 \\
			& FFTformer $\rightarrow$ FourLLIE~\cite{kong2023efficient,wang2023fourllie} & 21.95 & 0.7104 & 0.3955 & 40.09 & 5.345 & \textcolor{blue}{5.350} & 37.88 & 5.853 & 4.153 \\
			\midrule
			& Retinexformer~\cite{cai2023retinexformer} & 27.78 & 0.8260 & 0.2425 & 45.88 & 4.476 & 6.186 & 36.28 & 4.625 & 6.023 \\
			& FourLLIE~\cite{wang2023fourllie} & 24.82 & 0.7465 & 0.3118 & 37.64 & 5.322 & 6.565 & 32.12 & 5.364 & 6.053 \\
			& MIMO-UNet~\cite{cho2021rethinking} & 25.44 & 0.8822 & 0.1444 & 59.74 & 5.174 & 5.649 & 40.24 & 6.255 & 4.240 \\
			& FFTformer~\cite{kong2023efficient} & 26.33 & 0.8995 & 0.1059 & 63.49 & 5.398 & 5.441 & 41.48 & 6.255 & \textcolor{blue}{4.150} \\
			& Restormer~\cite{zamir2022restormer} & 29.50 & 0.8715 & 0.1688 & 57.43 & 5.101 & 5.984 & 42.88 & 5.211 & 5.647 \\
			\multirow{-6}{*}{\makecell[c]{Retrained\\methods}} & NAFNet~\cite{chen2022simple} & 28.19 & 0.8942 & 0.1238 & 60.19 & 5.357 & 5.610 & 42.99 & 5.150 & 5.333 \\
			\midrule
			\multirow{5}{*}{\makecell[c]{Joint\\restoration\\methods}} & LEDNet~\cite{zhou2022lednet} & 28.81 & 0.8588 & 0.1552 & 57.94 & 5.147 & 5.562 & 43.49 & 5.421 & 5.436 \\
			& LIEDNet~\cite{liu2025liednet} & 30.51 & 0.8891 & 0.1182 & 62.37 & 5.505 & 5.470 & \textcolor{blue}{44.75} & 5.531 & 5.129 \\
			& DarkIR~\cite{feijoo2025darkir} & 30.38 & 0.8913 & 0.1290 & 59.23 & 5.331 & 5.530 & 44.32 & 5.374 & 5.260 \\
			& FDN~\cite{tu2025fourier} & \textcolor{blue}{32.06} & \textcolor{red}{0.9259} & \textcolor{blue}{0.0789} & \textcolor{blue}{65.07} & \textcolor{blue}{5.714} & 5.383 & 37.06 & \textcolor{red}{6.866} & 4.153 \\
			& \cellcolor{black!7}\textbf{DPG-Net (Ours)} & \cellcolor{black!7}\textcolor{red}{32.94} & \cellcolor{black!7}\textcolor{blue}{0.9147} & \cellcolor{black!7}\textcolor{red}{0.0782} & \cellcolor{black!7}\textcolor{red}{65.81} & \cellcolor{black!7}\textcolor{red}{5.924} & \cellcolor{black!7}\textcolor{red}{5.004} & \cellcolor{black!7}\textcolor{red}{48.91} & \cellcolor{black!7}\textcolor{blue}{6.434} & \cellcolor{black!7}\textcolor{red}{4.130} \\
			\bottomrule
		\end{tabular*}
	\end{table*}

	\section{Experiments}
	\subsection{Experimental Setting} \label{subsec:setting}
	{
		\vspace{0.5em}\noindent\textbf{Datasets and Evaluation.} We train and evaluate DPG-Net on LOL-Blur~\cite{zhou2022lednet}, which contains 10,200 synthetic training pairs and 1,800 test pairs. We further evaluate DPG-Net on 1,354 unpaired real-world images from Real-LOL-Blur~\cite{zhou2022lednet}. 
		On LOL-Blur, we evaluate all methods following the protocol used in prior studies~\cite{shang2024multi,zhou2023pyramid,hou2023global}.
		We report PSNR, SSIM, and LPIPS on LOL-Blur and the three no-reference metrics MUSIQ~\cite{ke2021musiq}, NRQM~\cite{ma2017learning}, and NIQE~\cite{mittal2012making} on both datasets.
		
		\vspace{0.5em}\noindent\textbf{Training Configuration.} We implement DPG-Net in PyTorch and train it for 600,000 iterations. We adopt progressive training~\cite{zamir2022restormer}, increasing the patch size from $128\times128$ to $384\times384$ while reducing the batch size from 16 to 2. We use AdamW with an initial learning rate of $2\times10^{-4}$ and cosine annealing with warm restarts.
	}
	
	\subsection{Comparison with Existing Methods}\label{subsec:comparison}
	We select baselines with publicly available implementations. Table~\ref{tab:main} groups the compared methods into three categories: cascaded combinations of low-light image enhancement and deblurring models, methods retrained for joint restoration, and dedicated joint restoration methods. The cascaded configurations consider both enhancement followed by deblurring and the reverse order. We compare these methods with DPG-Net on the same datasets using the evaluation protocol described above.

	\begin{figure*}[t]
		\centering
		\scriptsize
		\setlength{\tabcolsep}{1pt}
		\renewcommand{\arraystretch}{1}
		\newcommand{\syntheticcolwidth}{\dimexpr(\textwidth-12\tabcolsep)/7\relax}
		\begin{tabular}{@{}*{7}{c}@{}}
			\makebox[\syntheticcolwidth][c]{\footnotesize Input} &
			\makebox[\syntheticcolwidth][c]{\footnotesize LEDNet~\cite{zhou2022lednet}} &
			\makebox[\syntheticcolwidth][c]{\footnotesize LIEDNet~\cite{liu2025liednet}} &
			\makebox[\syntheticcolwidth][c]{\footnotesize DarkIR~\cite{feijoo2025darkir}} &
			\makebox[\syntheticcolwidth][c]{\footnotesize FDN~\cite{tu2025fourier}} &
			\makebox[\syntheticcolwidth][c]{\footnotesize DPG-Net (Ours)} &
			\makebox[\syntheticcolwidth][c]{\footnotesize GT} \\
			\includegraphics[width=\syntheticcolwidth]{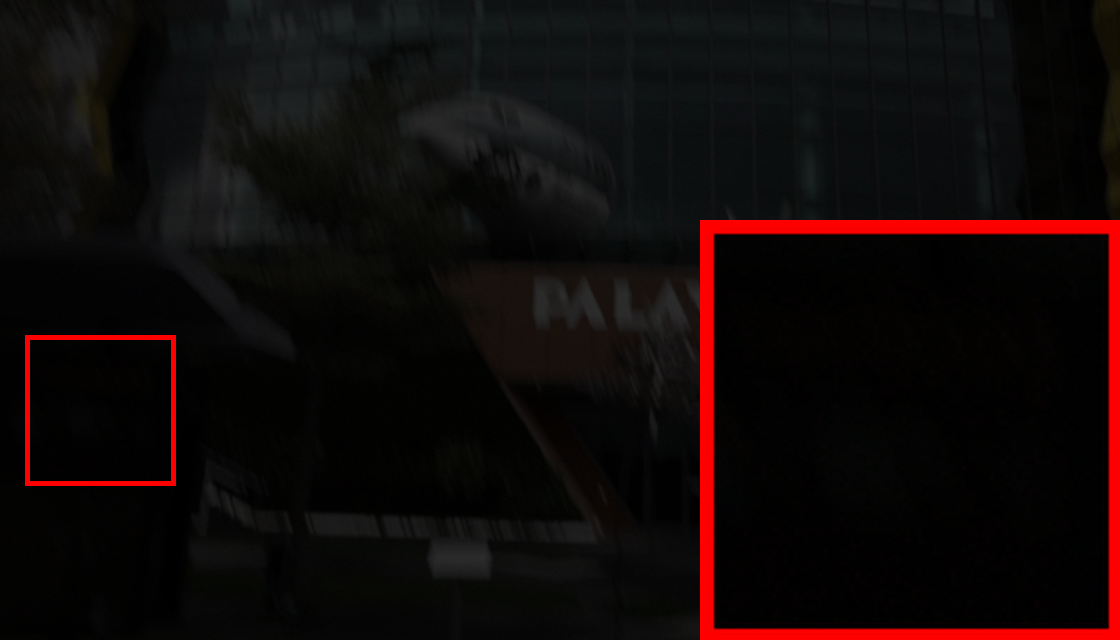} &
			\includegraphics[width=\syntheticcolwidth]{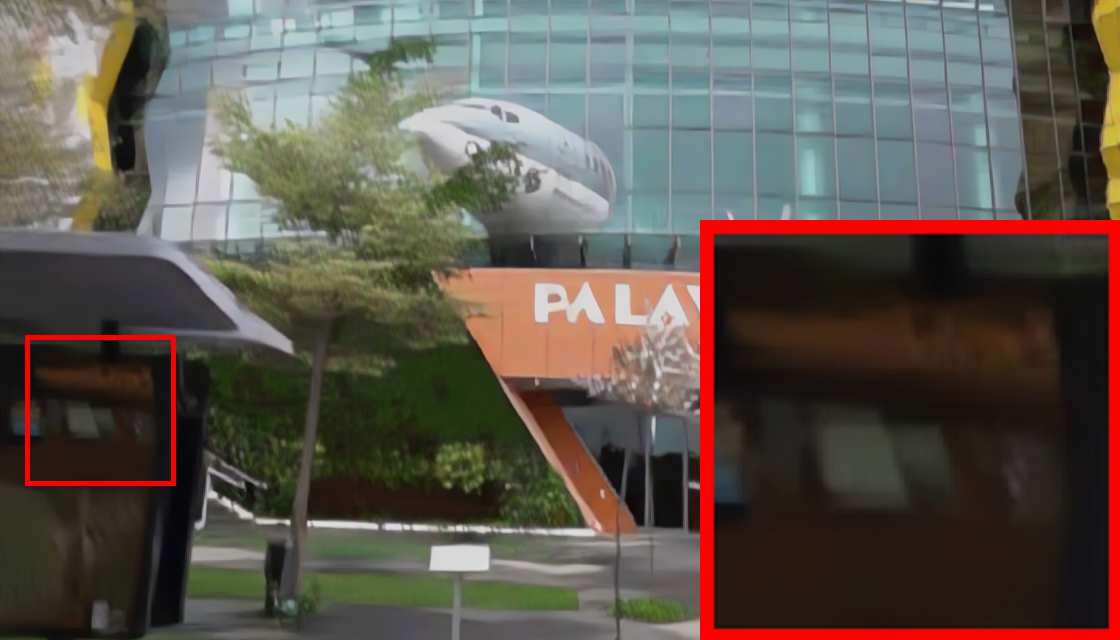} &
			\includegraphics[width=\syntheticcolwidth]{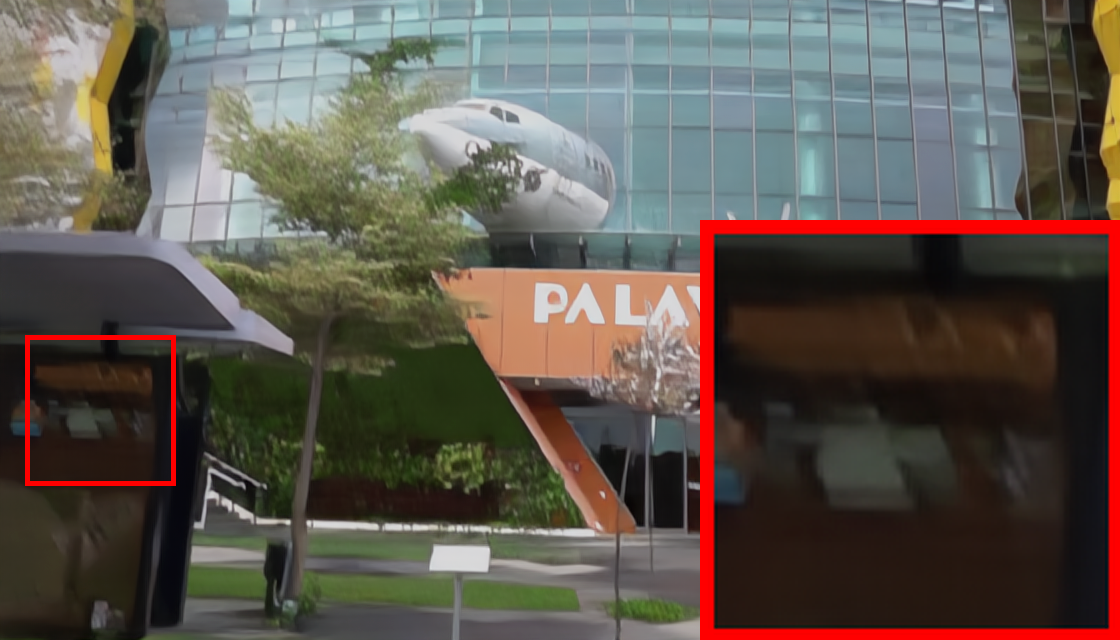} &
			\includegraphics[width=\syntheticcolwidth]{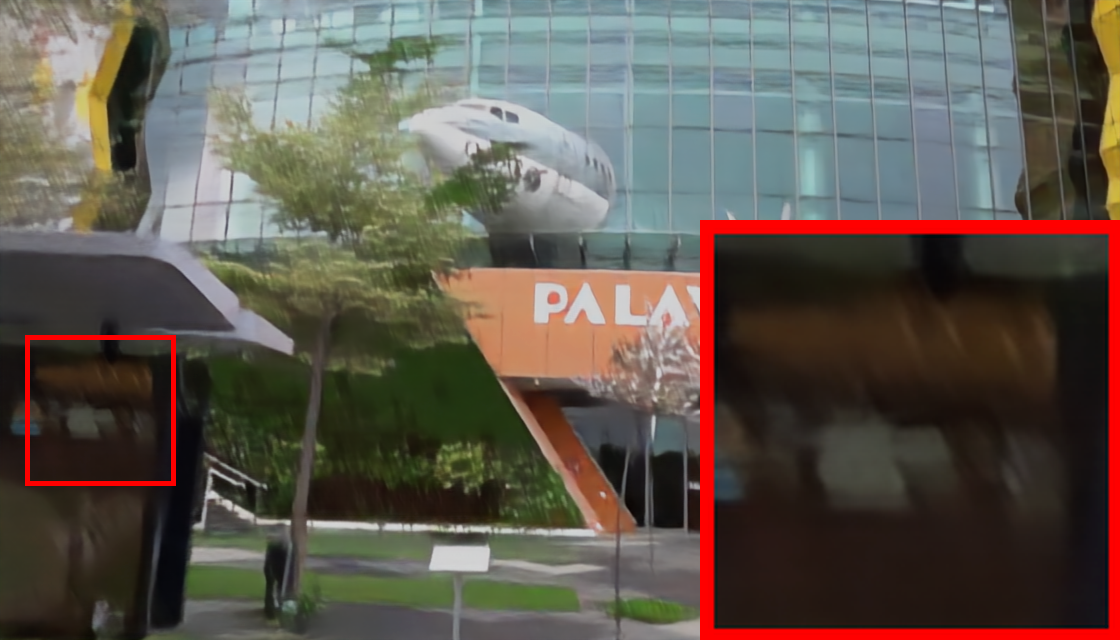} &
			\includegraphics[width=\syntheticcolwidth]{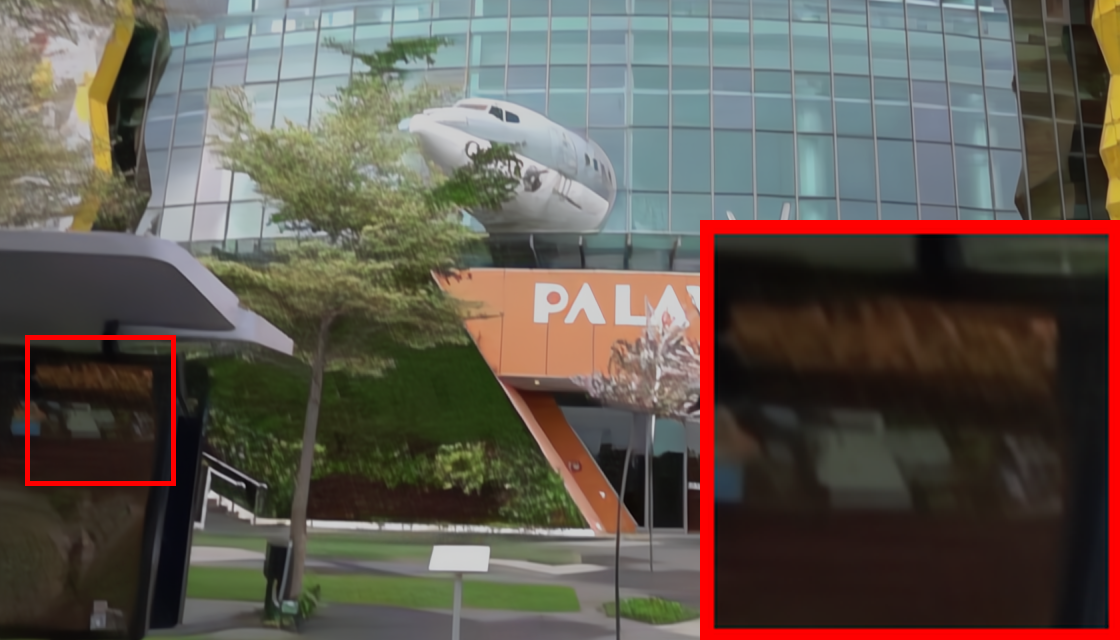} &
			\includegraphics[width=\syntheticcolwidth]{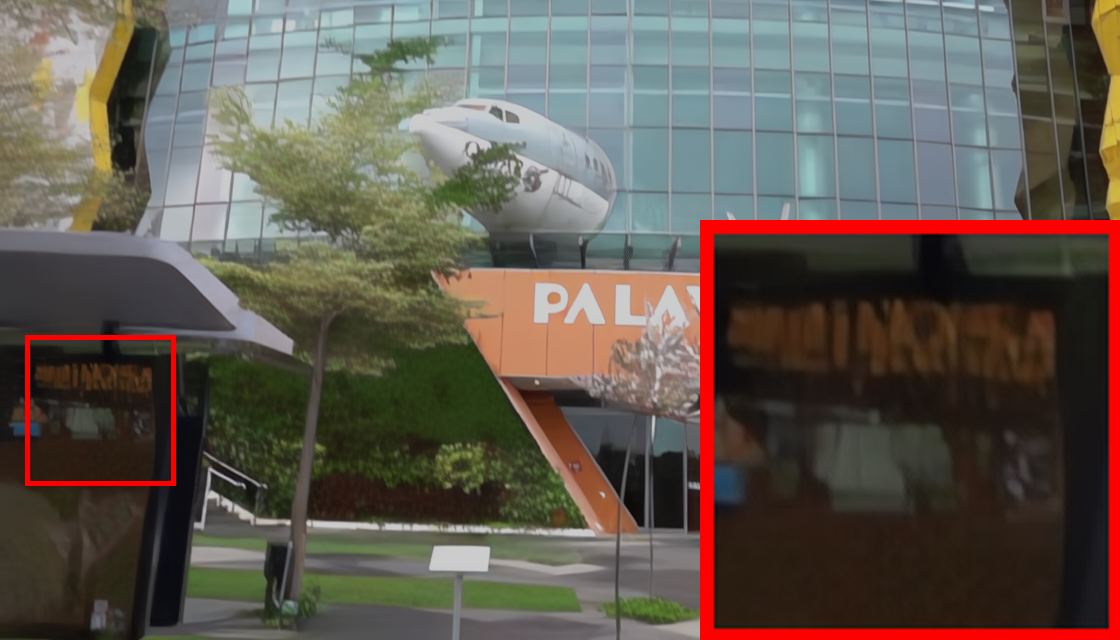} &
			\includegraphics[width=\syntheticcolwidth]{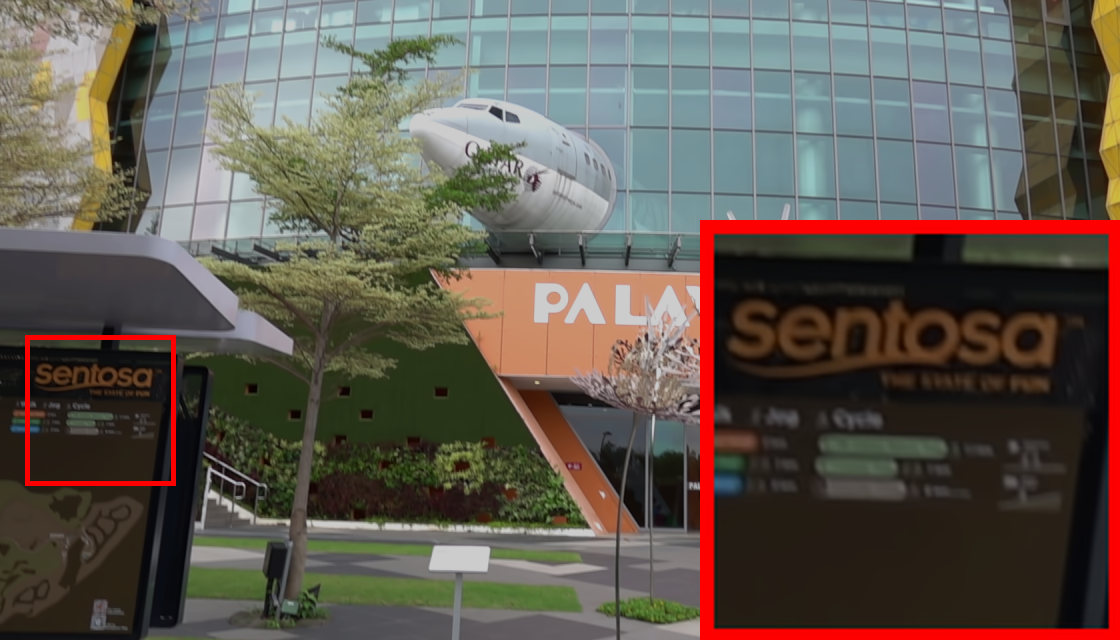} \\
			20.40\,/\,3.142\,/\,9.537 & 55.20\,/\,3.356\,/\,\textcolor{blue}{5.905} & 59.94\,/\,3.972\,/\,6.099 & 55.78\,/\,3.593\,/\,6.280 & \textcolor{blue}{64.34}\,/\,\textcolor{blue}{4.045}\,/\,6.351 & \textcolor{red}{64.50}\,/\,\textcolor{red}{4.250}\,/\,\textcolor{red}{4.922} & MUSIQ/NRQM/NIQE \\[2pt]
			\includegraphics[width=\syntheticcolwidth]{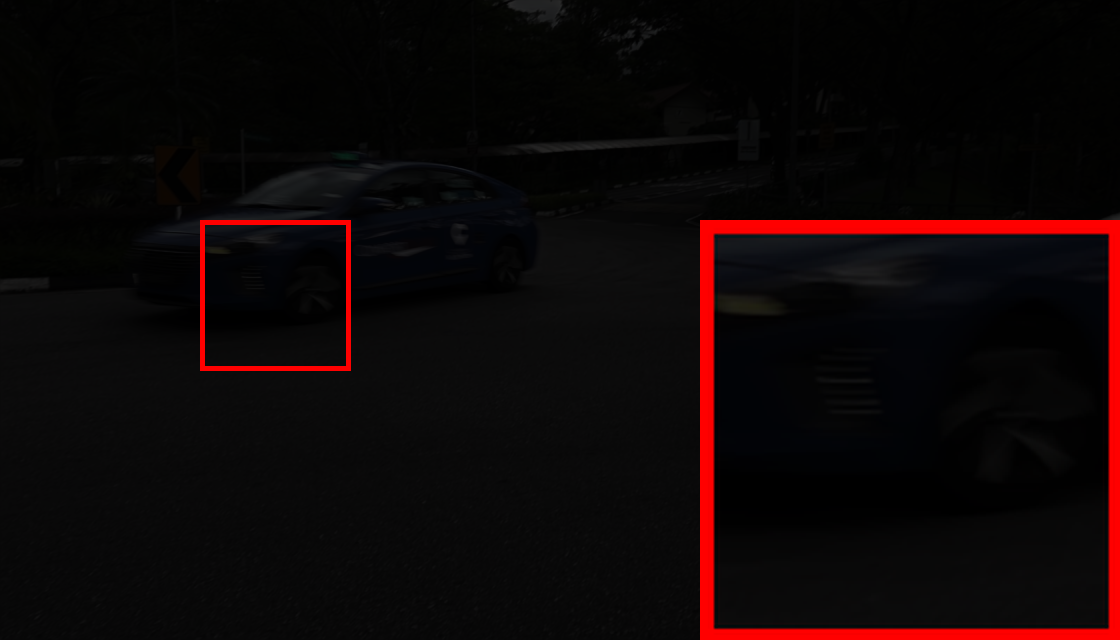} &
			\includegraphics[width=\syntheticcolwidth]{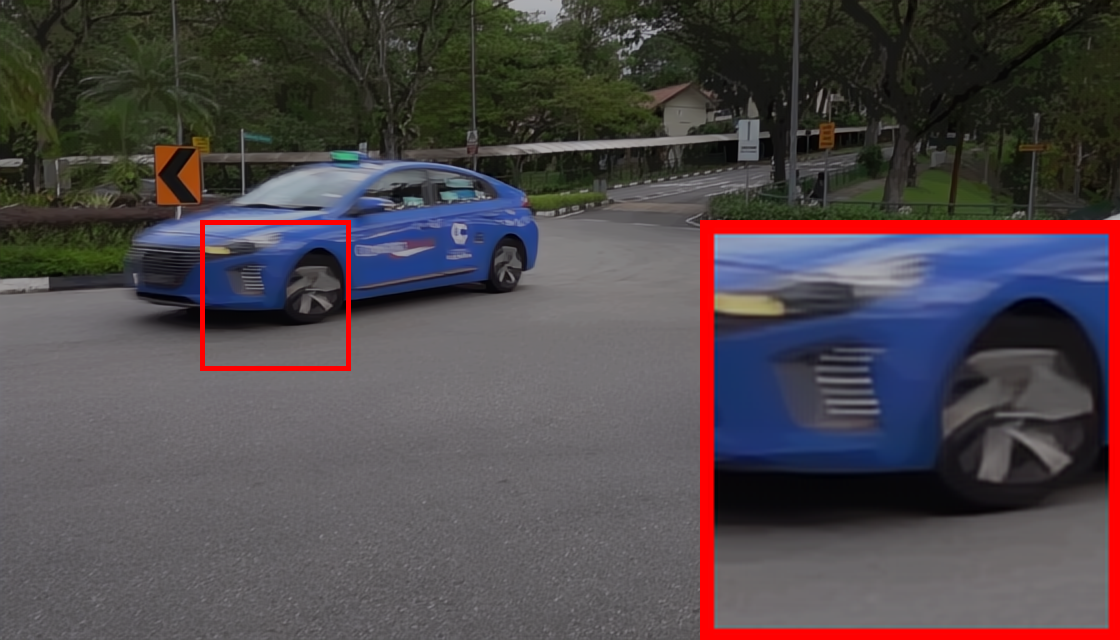} &
			\includegraphics[width=\syntheticcolwidth]{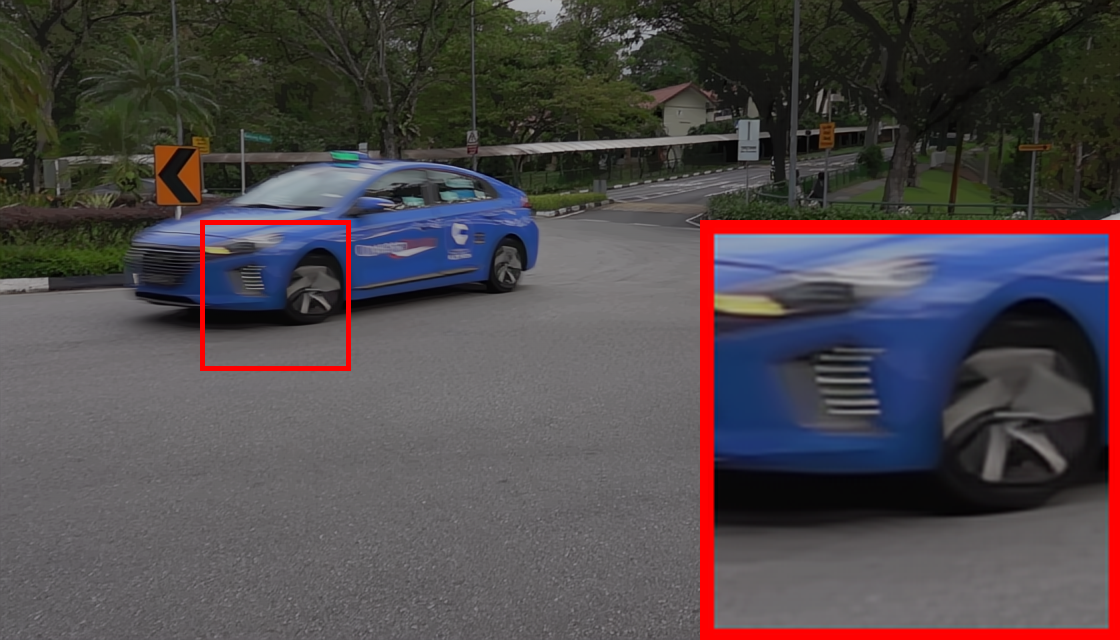} &
			\includegraphics[width=\syntheticcolwidth]{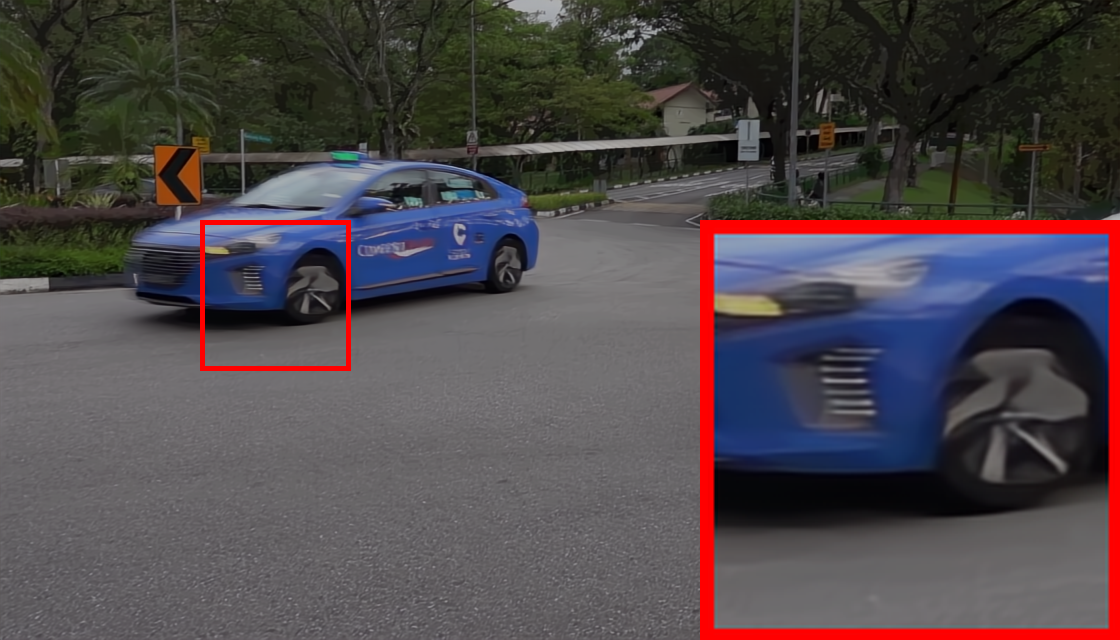} &
			\includegraphics[width=\syntheticcolwidth]{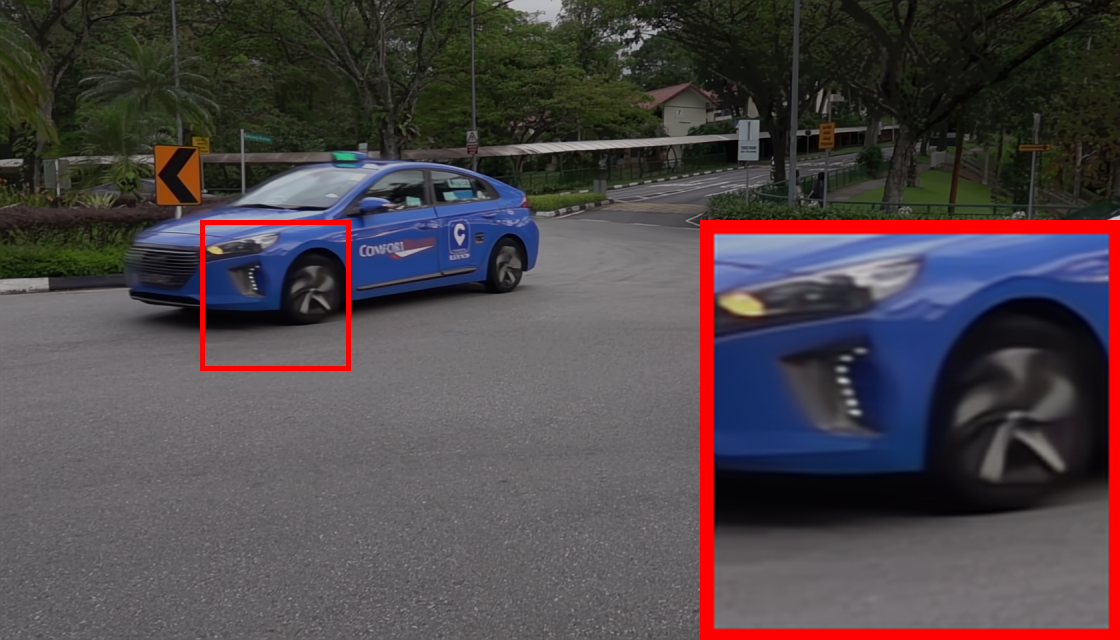} &
			\includegraphics[width=\syntheticcolwidth]{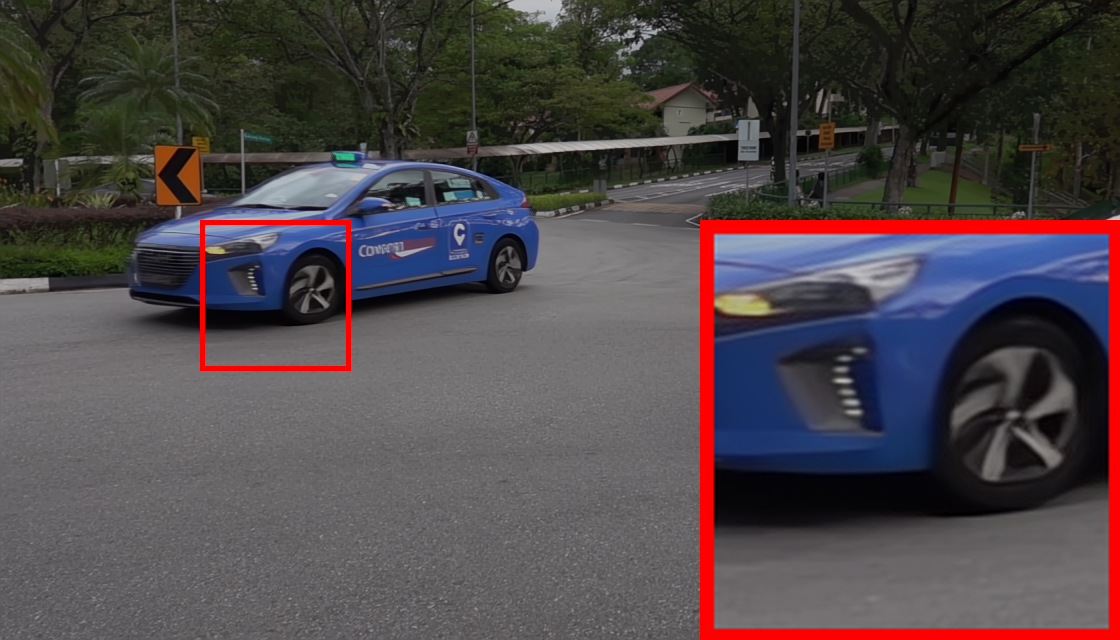} &
			\includegraphics[width=\syntheticcolwidth]{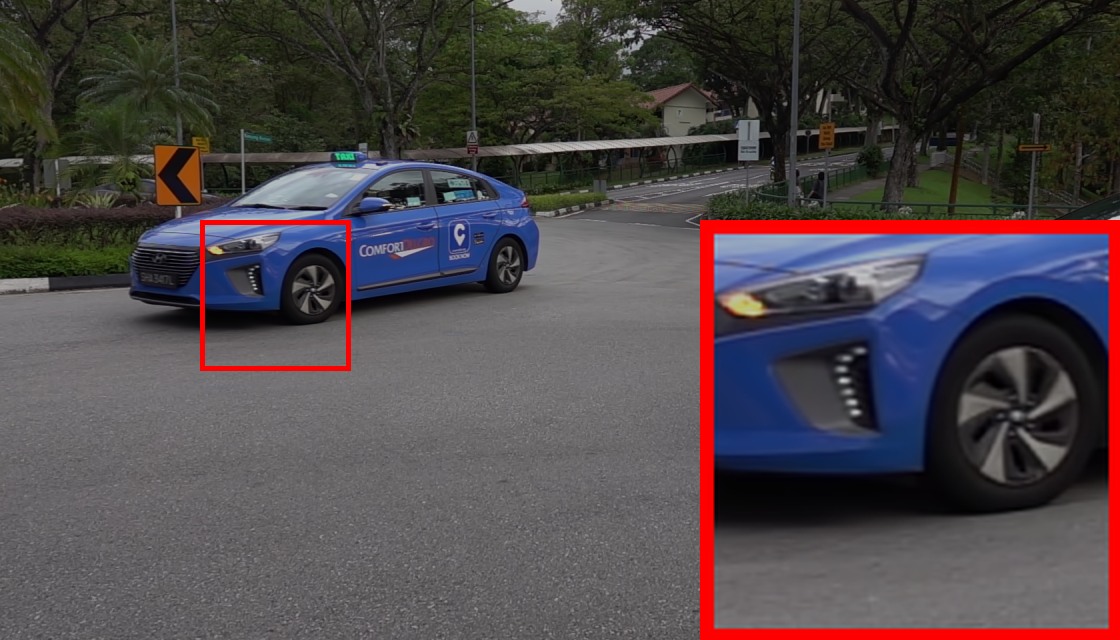} \\
			25.51\,/\,3.235\,/\,8.275 & 67.17\,/\,8.623\,/\,4.515 & \textcolor{blue}{70.54}\,/\,9.022\,/\,4.068 & 69.53\,/\,8.776\,/\,4.067 & 70.17\,/\,\textcolor{red}{9.041}\,/\,\textcolor{blue}{3.968} & \textcolor{red}{70.95}\,/\,\textcolor{blue}{9.029}\,/\,\textcolor{red}{3.888} & MUSIQ/NRQM/NIQE \\[2pt]
			\includegraphics[width=\syntheticcolwidth]{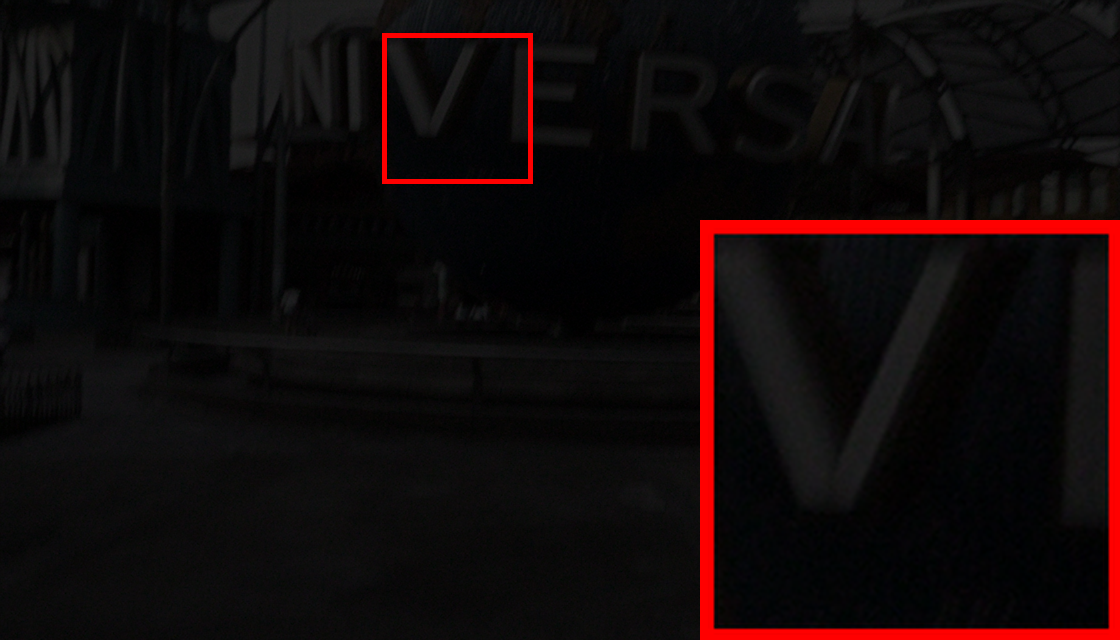} &
			\includegraphics[width=\syntheticcolwidth]{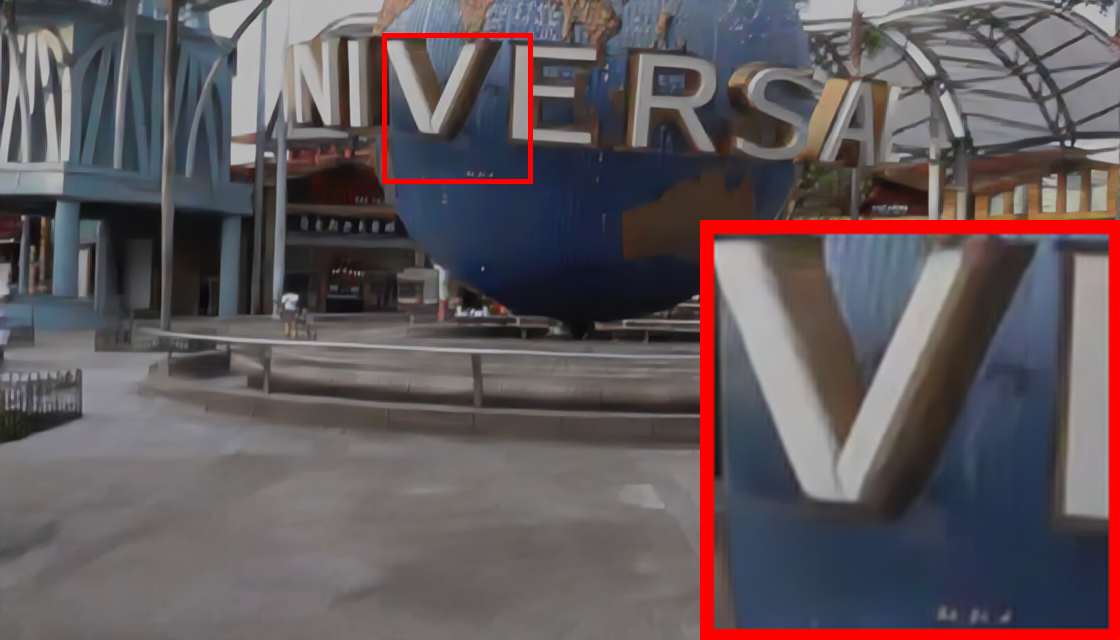} &
			\includegraphics[width=\syntheticcolwidth]{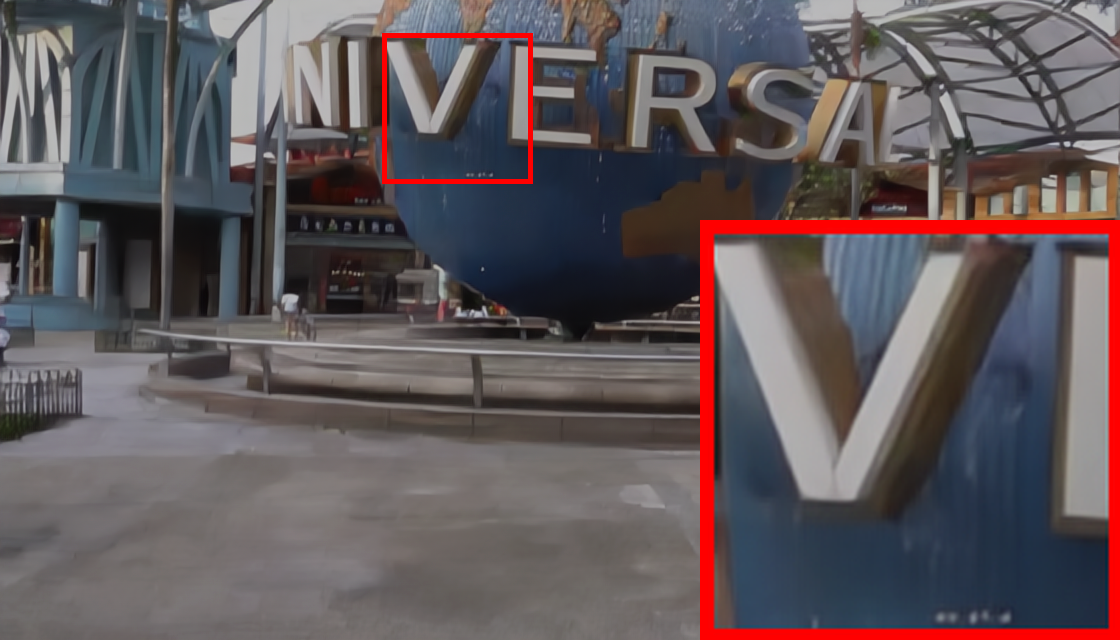} &
			\includegraphics[width=\syntheticcolwidth]{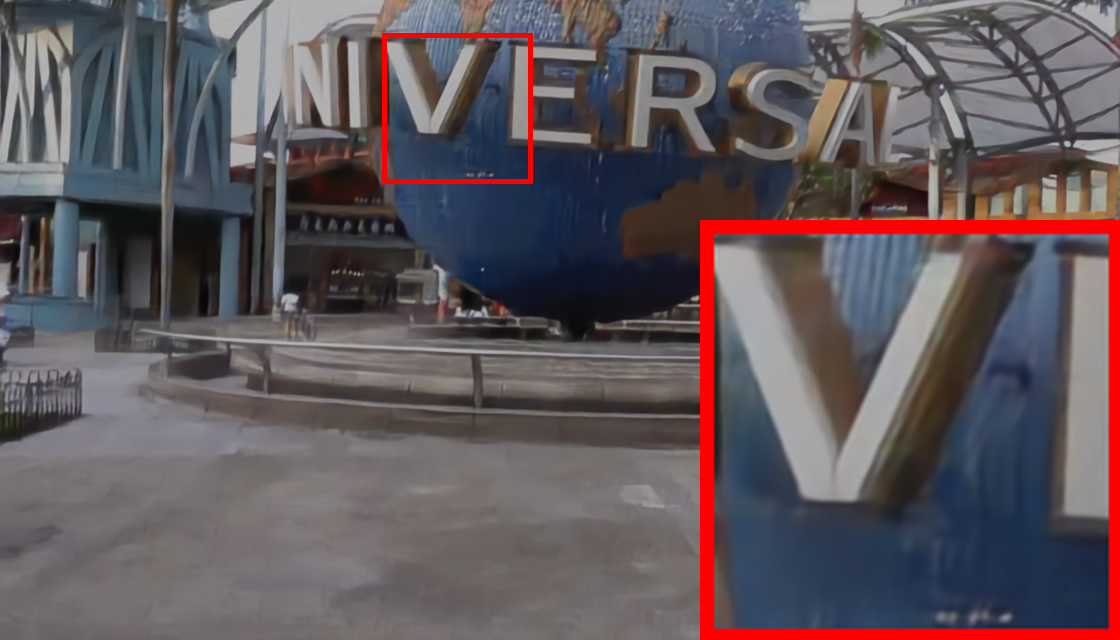} &
			\includegraphics[width=\syntheticcolwidth]{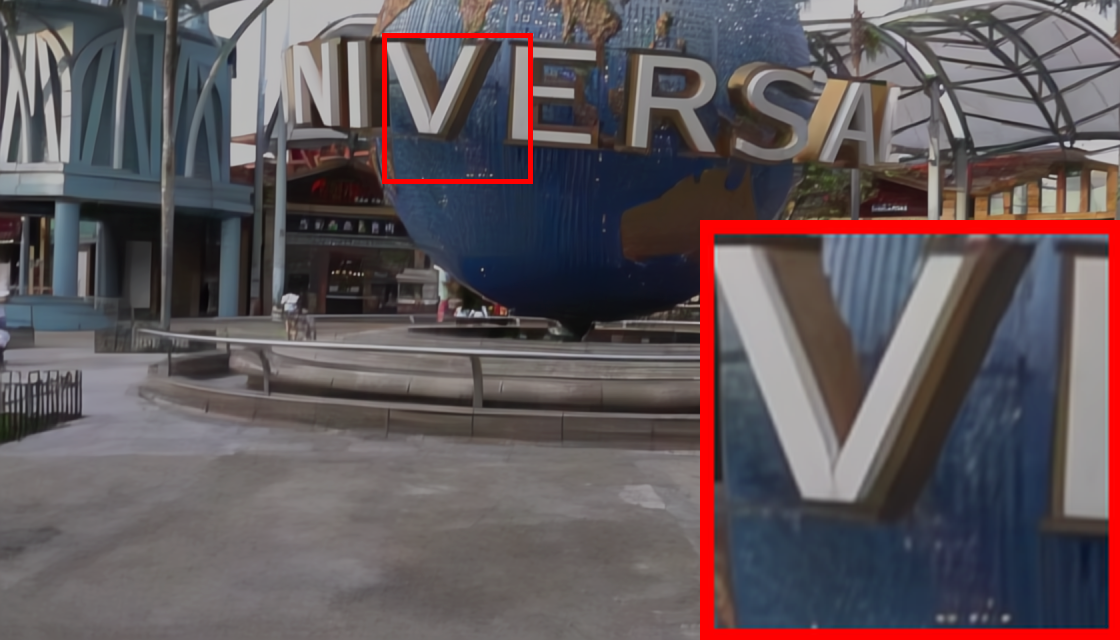} &
			\includegraphics[width=\syntheticcolwidth]{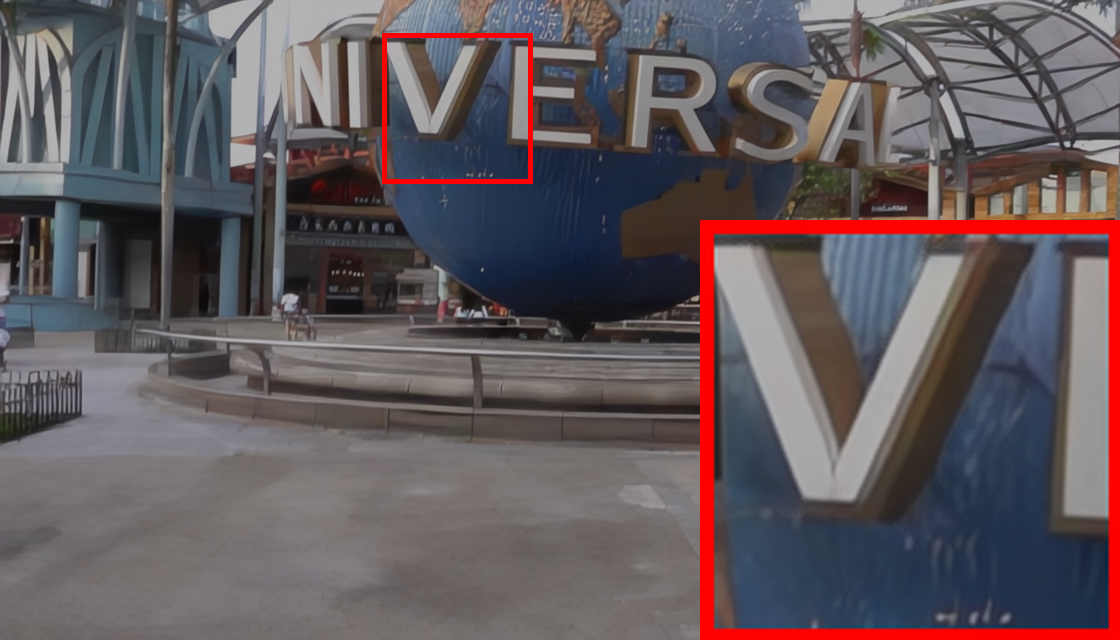} &
			\includegraphics[width=\syntheticcolwidth]{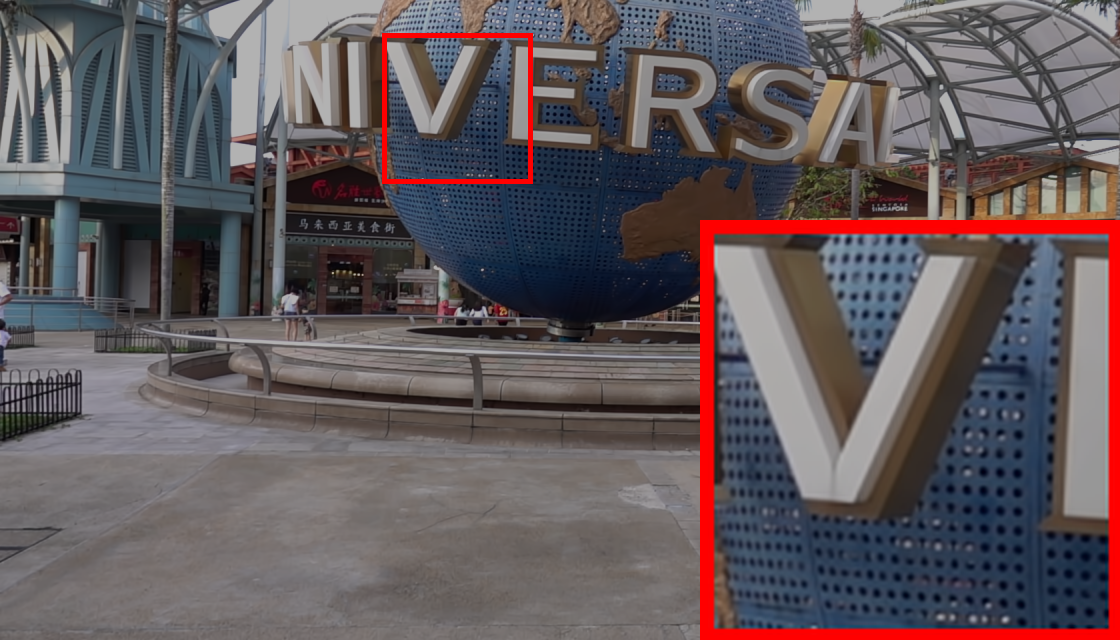} \\
			48.94\,/\,3.784\,/\,6.551 & 50.14\,/\,3.416\,/\,5.477 & 54.45\,/\,3.782\,/\,\textcolor{blue}{5.184} & 49.78\,/\,3.638\,/\,5.522 & \textcolor{blue}{55.06}\,/\,\textcolor{blue}{4.022}\,/\,5.277 & \textcolor{red}{57.19}\,/\,\textcolor{red}{4.477}\,/\,\textcolor{red}{4.976} & MUSIQ/NRQM/NIQE \\
		\end{tabular}
		\captionsetup{skip=2pt}
		\caption{Visual comparisons on the synthetic LOL-Blur dataset. %
		}
		\label{fig:synthetic}
	\end{figure*}

	\begin{figure*}[t!]
		\centering
		\scriptsize
		\setlength{\tabcolsep}{1pt}
		\renewcommand{\arraystretch}{1}
		\newcommand{\realcolwidth}{\dimexpr(\textwidth-10\tabcolsep)/6\relax}
		\begin{tabular}{@{}*{6}{c}@{}}
			\makebox[\realcolwidth][c]{\footnotesize Input} &
			\makebox[\realcolwidth][c]{\footnotesize LEDNet~\cite{zhou2022lednet}} &
			\makebox[\realcolwidth][c]{\footnotesize LIEDNet~\cite{liu2025liednet}} &
			\makebox[\realcolwidth][c]{\footnotesize DarkIR~\cite{feijoo2025darkir}} &
			\makebox[\realcolwidth][c]{\footnotesize FDN~\cite{tu2025fourier}} &
			\makebox[\realcolwidth][c]{\footnotesize DPG-Net (Ours)} \\
			{\includegraphics[width=\realcolwidth]{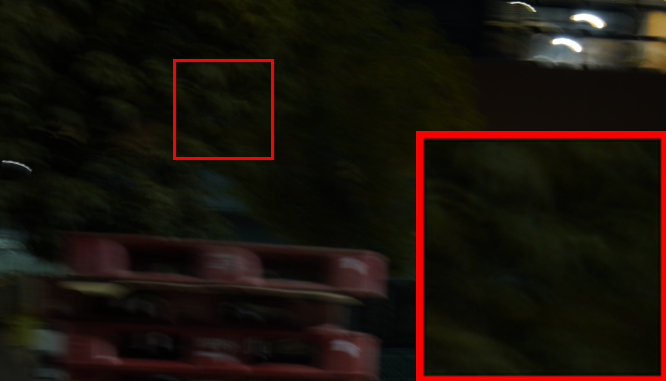}}&
			{\includegraphics[width=\realcolwidth]{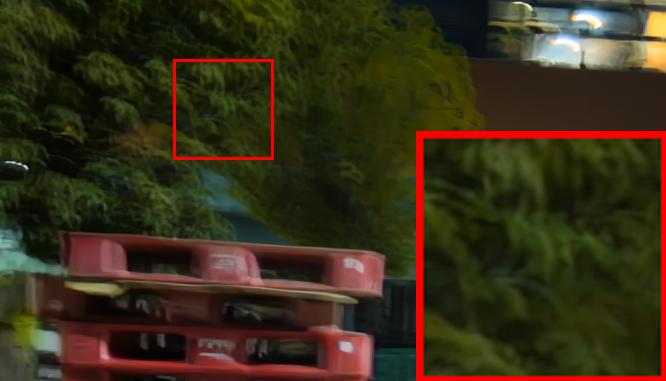}} &
			{\includegraphics[width=\realcolwidth]{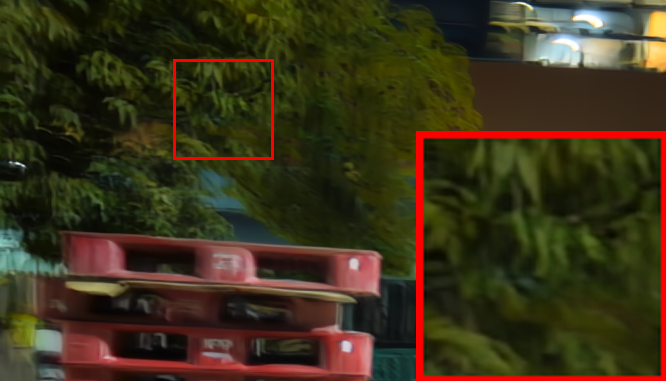}}&
			{\includegraphics[width=\realcolwidth]{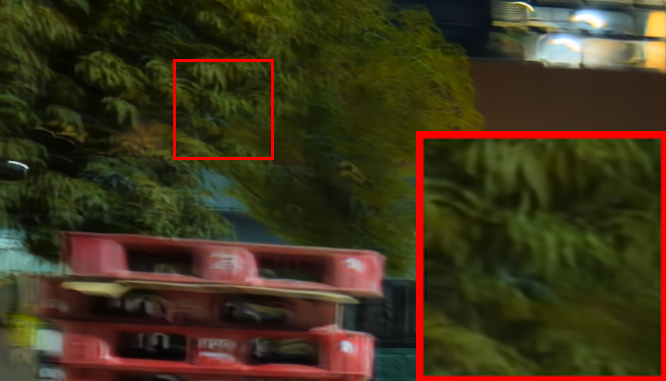}}&
			{\includegraphics[width=\realcolwidth]{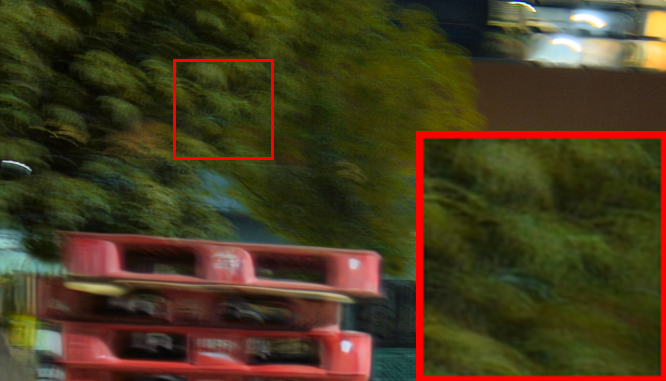}}&
			{\includegraphics[width=\realcolwidth]{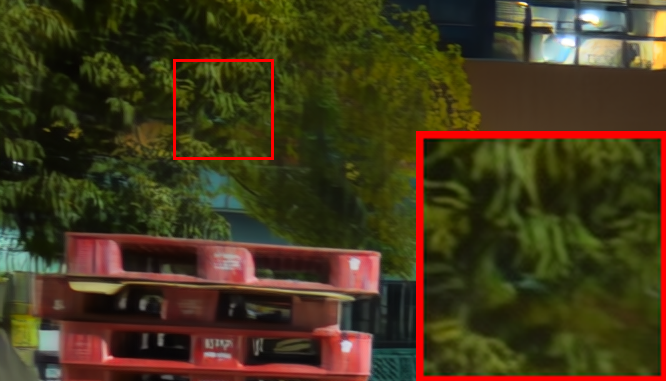}}\\
			18.12\,/\,4.150\,/\,6.782 & \textcolor{blue}{39.60}\,/\,4.066\,/\,5.332 & 38.35\,/\,3.824\,/\,5.384 & 31.37\,/\,3.965\,/\,4.757 & 31.43\,/\,\textcolor{red}{4.512}\,/\,\textcolor{blue}{4.700} & \textcolor{red}{46.56}\,/\,\textcolor{blue}{4.160}\,/\,\textcolor{red}{4.184} \\
			{\includegraphics[width=\realcolwidth]{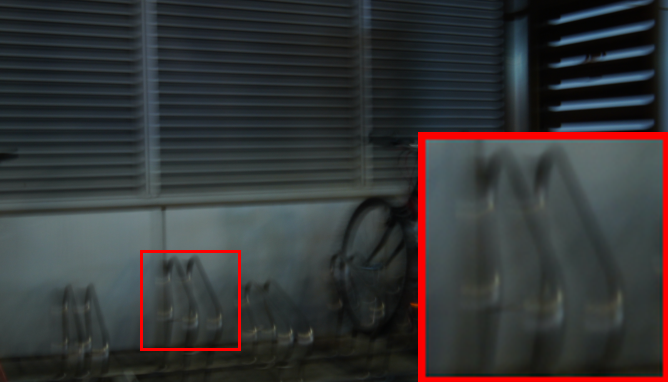}}&
			{\includegraphics[width=\realcolwidth]{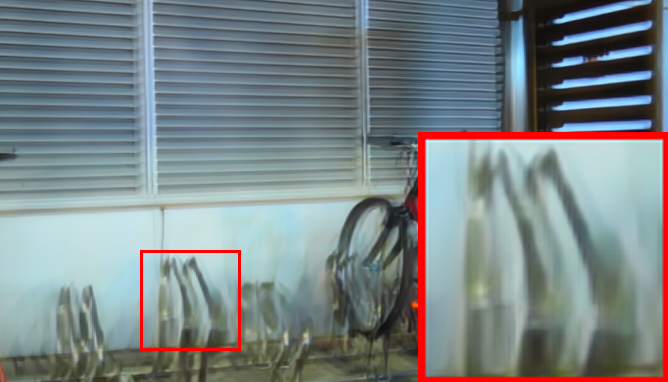}} &
			{\includegraphics[width=\realcolwidth]{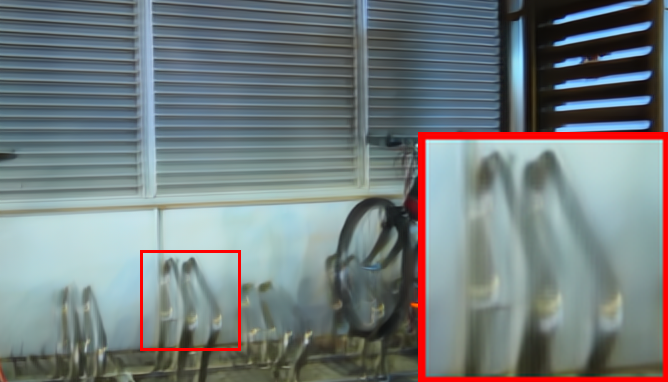}}&
			{\includegraphics[width=\realcolwidth]{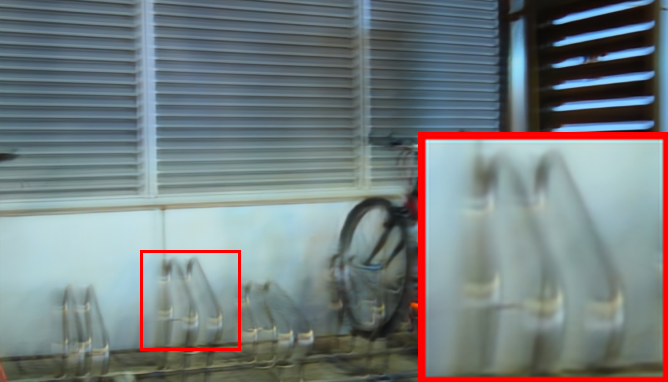}}&
			{\includegraphics[width=\realcolwidth]{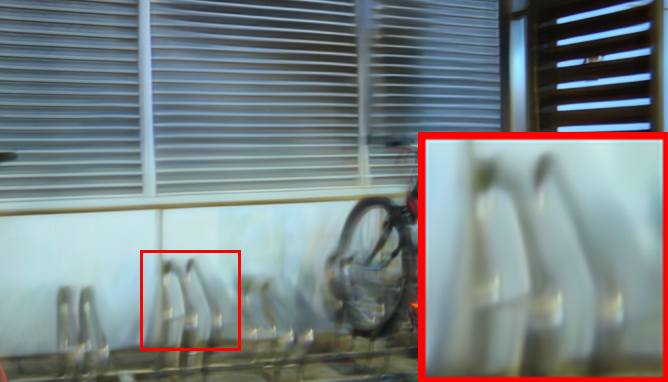}}&
			{\includegraphics[width=\realcolwidth]{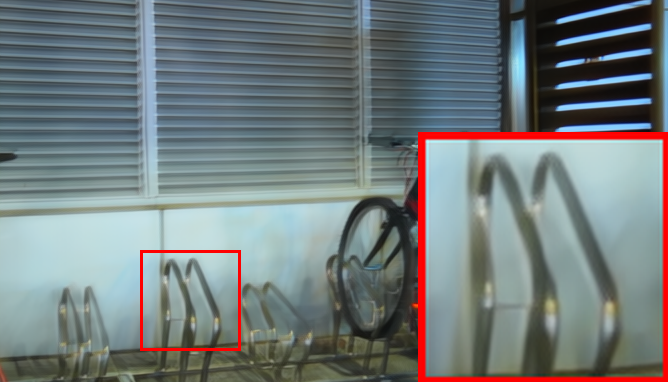}}\\
			38.28\,/\,3.417\,/\,5.845 & \textcolor{blue}{56.78}\,/\,4.112\,/\,4.856 & 55.87\,/\,4.076\,/\,4.320 & 43.95\,/\,3.818\,/\,4.839 & 48.52\,/\,\textcolor{blue}{4.120}\,/\,\textcolor{blue}{4.248} & \textcolor{red}{59.83}\,/\,\textcolor{red}{4.399}\,/\,\textcolor{red}{3.879} \\
			{\includegraphics[width=\realcolwidth]{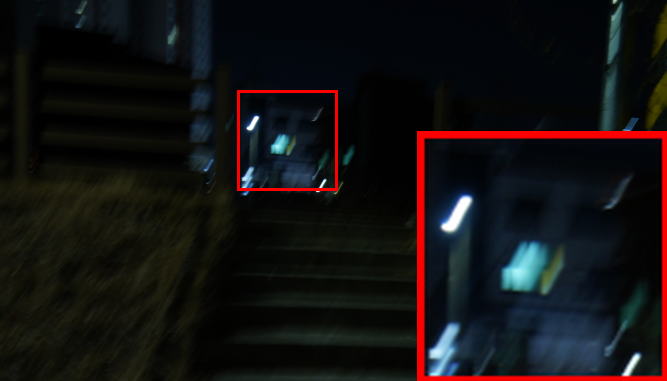}}&
			{\includegraphics[width=\realcolwidth]{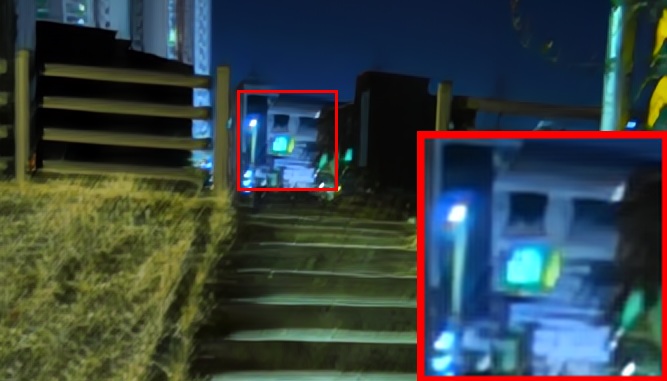}} &
			{\includegraphics[width=\realcolwidth]{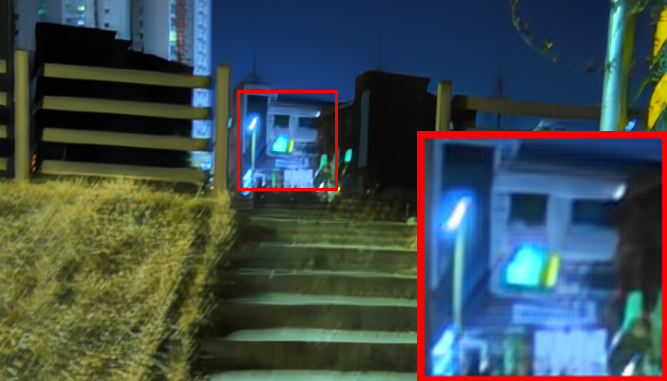}}&
			{\includegraphics[width=\realcolwidth]{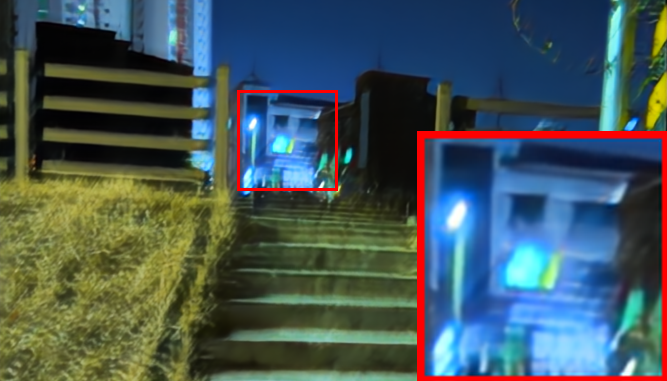}}&
			{\includegraphics[width=\realcolwidth]{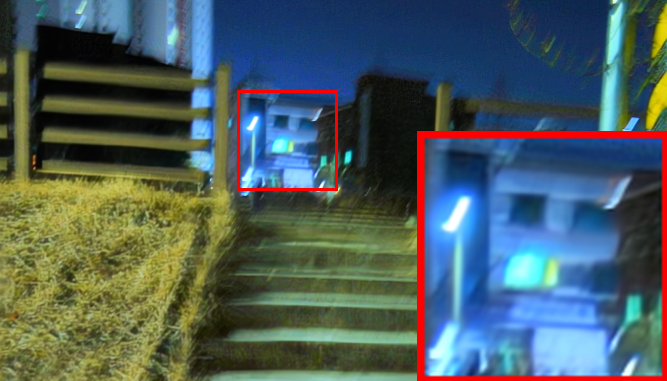}}&
			{\includegraphics[width=\realcolwidth]{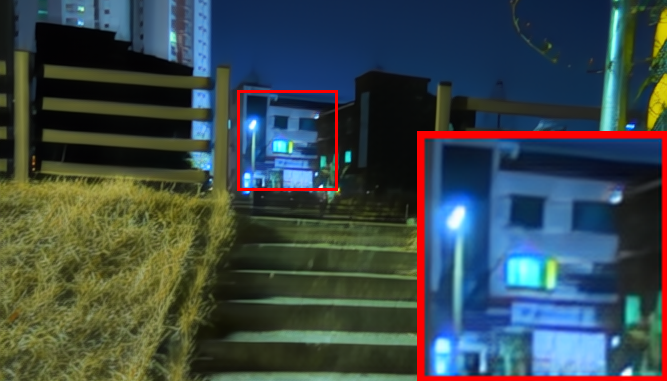}}\\
			22.13\,/\,5.049\,/\,7.191 & 38.35\,/\,5.041\,/\,4.576 & 45.83\,/\,5.799\,/\,\textcolor{blue}{4.124} & \textcolor{blue}{45.89}\,/\,4.913\,/\,4.628 & 37.19\,/\,\textcolor{red}{7.587}\,/\,4.210 & \textcolor{red}{52.70}\,/\,\textcolor{blue}{7.051}\,/\,\textcolor{red}{3.732} \\
		\end{tabular}
		
		\captionsetup{skip=2pt}
		\caption{Visual comparisons on the Real-LOL-Blur dataset without ground-truth images (MUSIQ / NRQM / NIQE, in order).}
		\label{fig:see1}
	\end{figure*}
	
	As shown in Table~\ref{tab:main}, cascaded methods struggle to restore images affected by both low light and blur. 
	When retrained for joint restoration, existing methods perform better than cascaded methods but generally fall short of methods specifically designed for this task. 
	On LOL-Blur, DPG-Net achieves a PSNR of 32.94~dB, suggesting that alleviating mapping conflicts helps the model restore local brightness more accurately and recover structural details more faithfully. 
	On Real-LOL-Blur, FDN ranks first in NRQM, a metric developed for super-resolution, yet its relatively low MUSIQ score of 37.06 suggests limited perceptual naturalness. DPG-Net achieves the highest MUSIQ score of 48.91, complementing its high fidelity on paired data with strong perceptual quality on real-world images.
	
	We select competitive joint restoration methods from Table~\ref{tab:main}. As shown in Fig.~\ref{fig:synthetic}, DPG-Net restores clearer structural details closer to ground truth on synthetic LOL-Blur, while competing methods exhibit residual blur and detail loss. On Real-LOL-Blur, DPG-Net achieves better perceptual quality with sharper details, fewer artifacts, and more natural illumination, as shown in Fig.~\ref{fig:see1}. These results are consistent with the roles of structural guidance and explicit illumination conditioning in addressing inter-task and intra-task mapping conflicts, respectively.
	
	\subsection{Ablation Study} \label{Ablation}
	We conduct ablation studies on LOL-Blur and Real-LOL-Blur to examine three aspects of DPG-Net: (a) module contributions, (b) SGM components, and (c) guidance strategy, as summarized in Table~\ref{tab:abs_components}. Groups (b) and (c) focus on the design of SGM, with IGM retained and the remaining network components unchanged across configurations.
	
	\vspace{0.5em}\noindent{\textbf{Effectiveness of Core Components and Mechanistic Analysis}}.
	As shown in group (a) of Table~\ref{tab:abs_components}, the baseline removes both SGM and IGM; the \textit{w/o SGM} variant retains IGM, whereas \textit{w/o IGM} retains SGM. The table details the performance gains achieved by integrating SGM and IGM. Adding SGM alone improves restoration performance over the baseline. This gain suggests that using structural priors to guide the reconstruction of high-frequency structural details helps alleviate the mapping conflict between noise suppression and structural reconstruction.
	
	To visualize the effect of structural refinement, Figs.~\ref{fig:edge-abs}(b) and (c) compare the structural priors before and after refinement by MS-SR in the same model. Before MS-SR, the initial structures extracted by DS-SE contain significant noise and blur due to the composite degradations, as shown in Fig.~\ref{fig:edge-abs}(b). After MS-SR, the refined structures exhibit clearer edges and textures, providing structural guidance to the deep layers of DPG-Net, as shown in Fig.~\ref{fig:edge-abs}(c). Comparing the restoration results without and with SGM in Figs.~\ref{fig:edge-abs}(d) and (e), respectively, reveals significantly better visual quality in the latter. These visual results illustrate the benefits of extracting and refining structural information before using it for restoration guidance.
	
	\begin{table*}[t!]
		\centering
		\footnotesize
		\setlength{\tabcolsep}{1.5pt}
		\renewcommand{\arraystretch}{1.12}
		\caption{Ablation study on the synthetic LOL-Blur and real-world Real-LOL-Blur datasets: (a) module contributions, (b) SGM components, and (c) structural guidance strategies. Group (c) compares Output-level supervision and Bottleneck-level guidance with DPG-Net. The best results are highlighted in \textbf{bold}. Gray shading indicates our method.}
		\label{tab:abs_components}
		\newcommand{\ablationscorewidth}{\dimexpr(\textwidth-0.30\textwidth-20\tabcolsep)/9\relax}
		\begin{tabular*}{\textwidth}{@{}>{\centering\arraybackslash}p{0.12\textwidth}p{0.18\textwidth}*{9}{>{\centering\arraybackslash}p{\ablationscorewidth}}@{}}
			\toprule
			\multirow{2.5}{*}{Category} & \multirow{2.5}{*}{Configuration} & \multicolumn{6}{c}{LOL-Blur~\cite{zhou2022lednet}} & \multicolumn{3}{c}{Real-LOL-Blur~\cite{zhou2022lednet}} \\
			\cmidrule(lr){3-8} \cmidrule(lr){9-11}
			& & PSNR$\uparrow$ & SSIM$\uparrow$ & LPIPS$\downarrow$ & MUSIQ$\uparrow$ & NRQM$\uparrow$ & NIQE$\downarrow$ & MUSIQ$\uparrow$ & NRQM$\uparrow$ & NIQE$\downarrow$ \\
			\midrule
			\multirow{4}{*}{\makecell[c]{(a) Module\\contributions}} & Baseline & 29.98 & 0.8970 & 0.0898 & 63.42 & 4.900 & 5.935 & 46.22 & 5.980 & 4.605 \\
			& w/o SGM & 31.08 & 0.9064 & 0.0876 & 63.84 & 5.055 & 5.526 & 46.81 & 6.201 & 4.422 \\
			& w/o IGM & 32.35 & 0.9082 & 0.0853 & 64.34 & 5.314 & 5.373 & 46.89 & 6.316 & 4.178 \\
			& \cellcolor{black!7}\textbf{DPG-Net (Ours)} & \cellcolor{black!7}\textbf{32.94} & \cellcolor{black!7}\textbf{0.9147} & \cellcolor{black!7}\textbf{0.0782} & \cellcolor{black!7}\textbf{65.81} & \cellcolor{black!7}\textbf{5.924} & \cellcolor{black!7}\textbf{5.004} & \cellcolor{black!7}\textbf{48.91} & \cellcolor{black!7}\textbf{6.434} & \cellcolor{black!7}\textbf{4.130} \\
			\midrule
			\multirow{4}{*}{\makecell[c]{(b) SGM\\components}} & w/o HE and MS-SR & 31.08 & 0.9064 & 0.0876 & 63.84 & 5.055 & 5.526 & 46.81 & 6.201 & 4.422 \\
			& w/o MS-SR & 31.55 & 0.9068 & 0.0854 & 64.02 & 5.481 & 5.555 & 46.58 & 6.189 & 4.351 \\
			& w/o HE & 31.72 & 0.9098 & 0.0822 & 64.58 & 5.772 & 5.366 & 47.29 & 6.322 & 4.310 \\
			& \cellcolor{black!7}\textbf{DPG-Net (Ours)} & \cellcolor{black!7}\textbf{32.94} & \cellcolor{black!7}\textbf{0.9147} & \cellcolor{black!7}\textbf{0.0782} & \cellcolor{black!7}\textbf{65.81} & \cellcolor{black!7}\textbf{5.924} & \cellcolor{black!7}\textbf{5.004} & \cellcolor{black!7}\textbf{48.91} & \cellcolor{black!7}\textbf{6.434} & \cellcolor{black!7}\textbf{4.130} \\
			\midrule
			\multirow{3}{*}{\makecell[c]{(c) Guidance\\strategy}} & Output-level supervision & 31.22 & 0.9064 & 0.0889 & 64.84 & 5.574 & 5.586 & 45.19 & 6.203 & 4.395 \\
			& Bottleneck-level guidance & 31.04 & 0.8985 & 0.0976 & 64.14 & 5.235 & 5.615 & 45.92 & 6.234 & 4.403 \\
			& \cellcolor{black!7}\textbf{DPG-Net (Ours)} & \cellcolor{black!7}\textbf{32.94} & \cellcolor{black!7}\textbf{0.9147} & \cellcolor{black!7}\textbf{0.0782} & \cellcolor{black!7}\textbf{65.81} & \cellcolor{black!7}\textbf{5.924} & \cellcolor{black!7}\textbf{5.004} & \cellcolor{black!7}\textbf{48.91} & \cellcolor{black!7}\textbf{6.434} & \cellcolor{black!7}\textbf{4.130} \\
			\bottomrule
		\end{tabular*}
	\end{table*}

\begin{figure}[!t] %
		\small 
		\centering
		\setlength\tabcolsep{2pt}
		\renewcommand\arraystretch{0.5} 
		\resizebox{\linewidth}{!}{%
			\begin{tabular}{ccc}
				{\includegraphics[width=0.33\columnwidth]{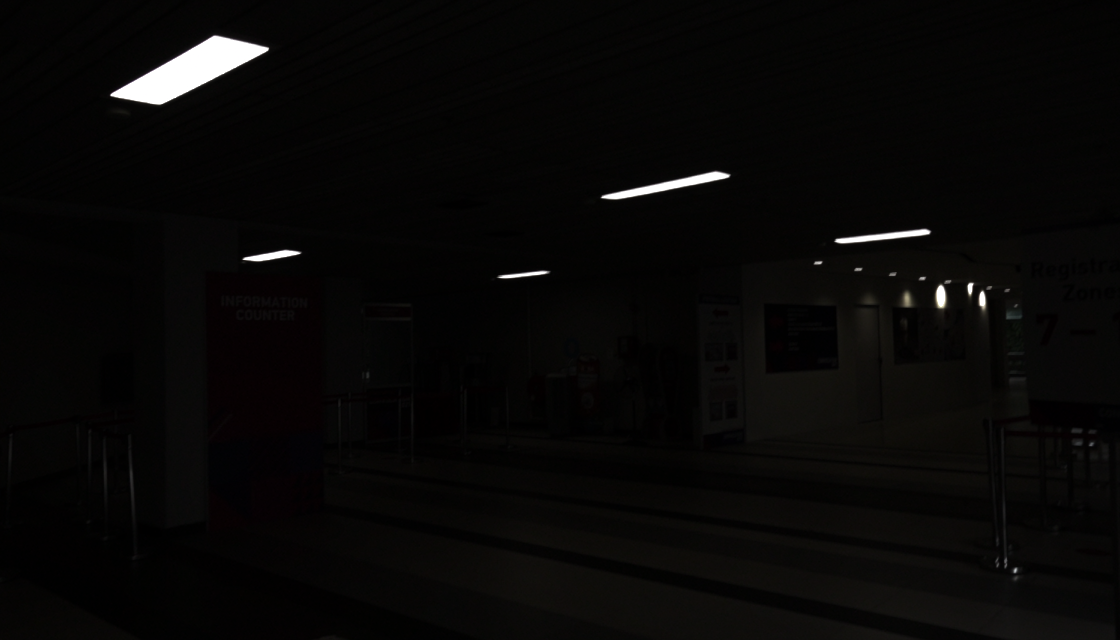}}& 
				{\includegraphics[width=0.33\columnwidth]{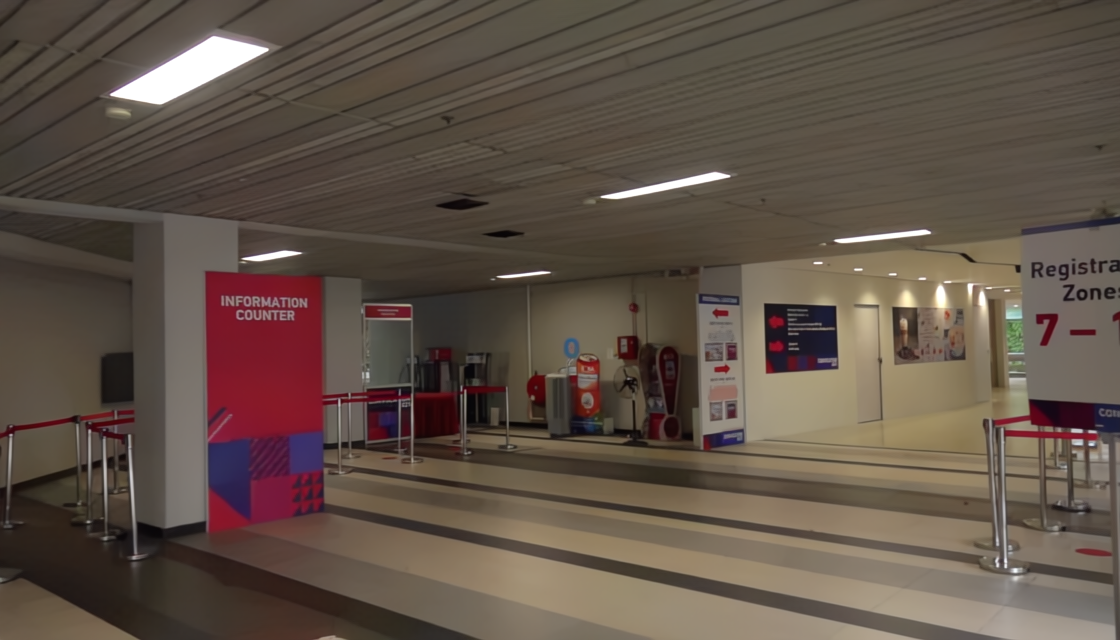}}& 
				{\includegraphics[width=0.33\columnwidth]{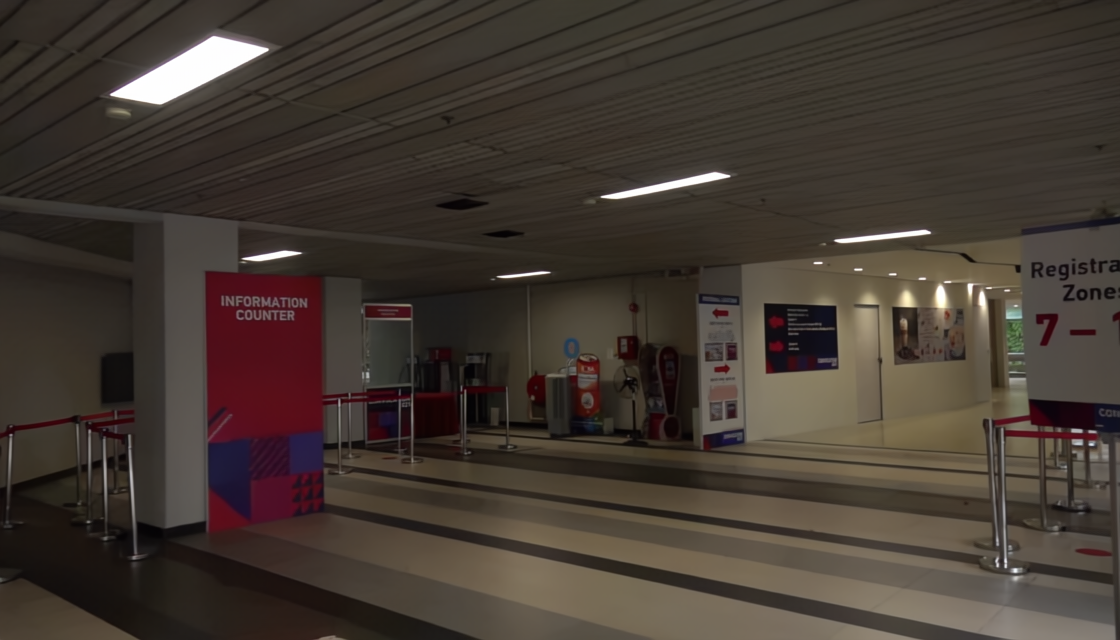}}\\
				\makebox[0.33\columnwidth][c]{(a) Input} 
				& 
				\makebox[0.33\columnwidth][c]{(b) Interactive $+5\%$} &
				\makebox[0.33\columnwidth][c]{(c) Interactive $-5\%$} \\
				{\includegraphics[width=0.33\columnwidth]{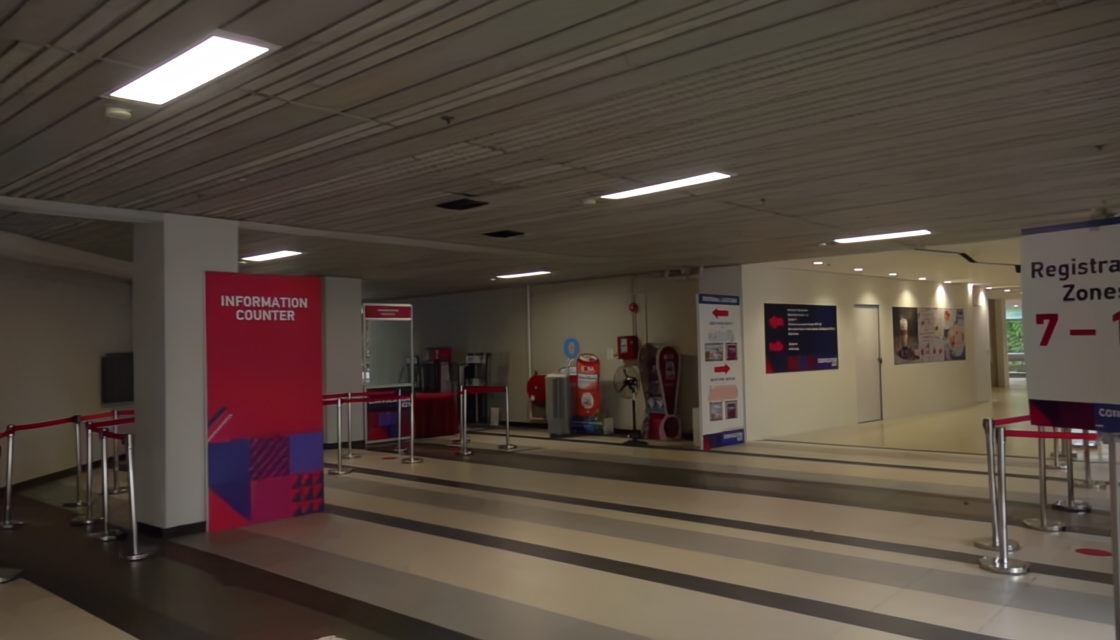}}&
				{\includegraphics[width=0.33\columnwidth]{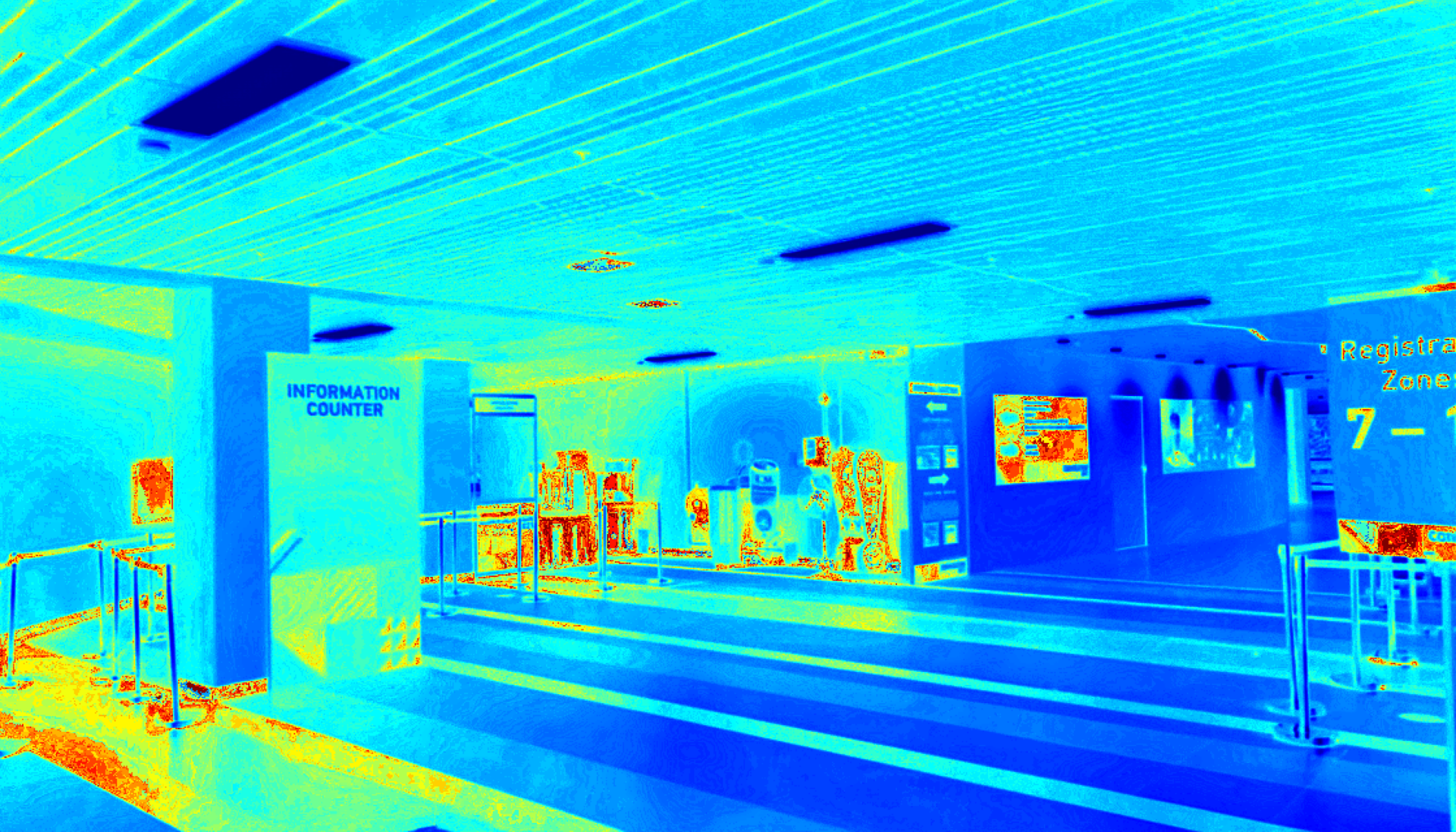}}&
				{\includegraphics[width=0.33\columnwidth]{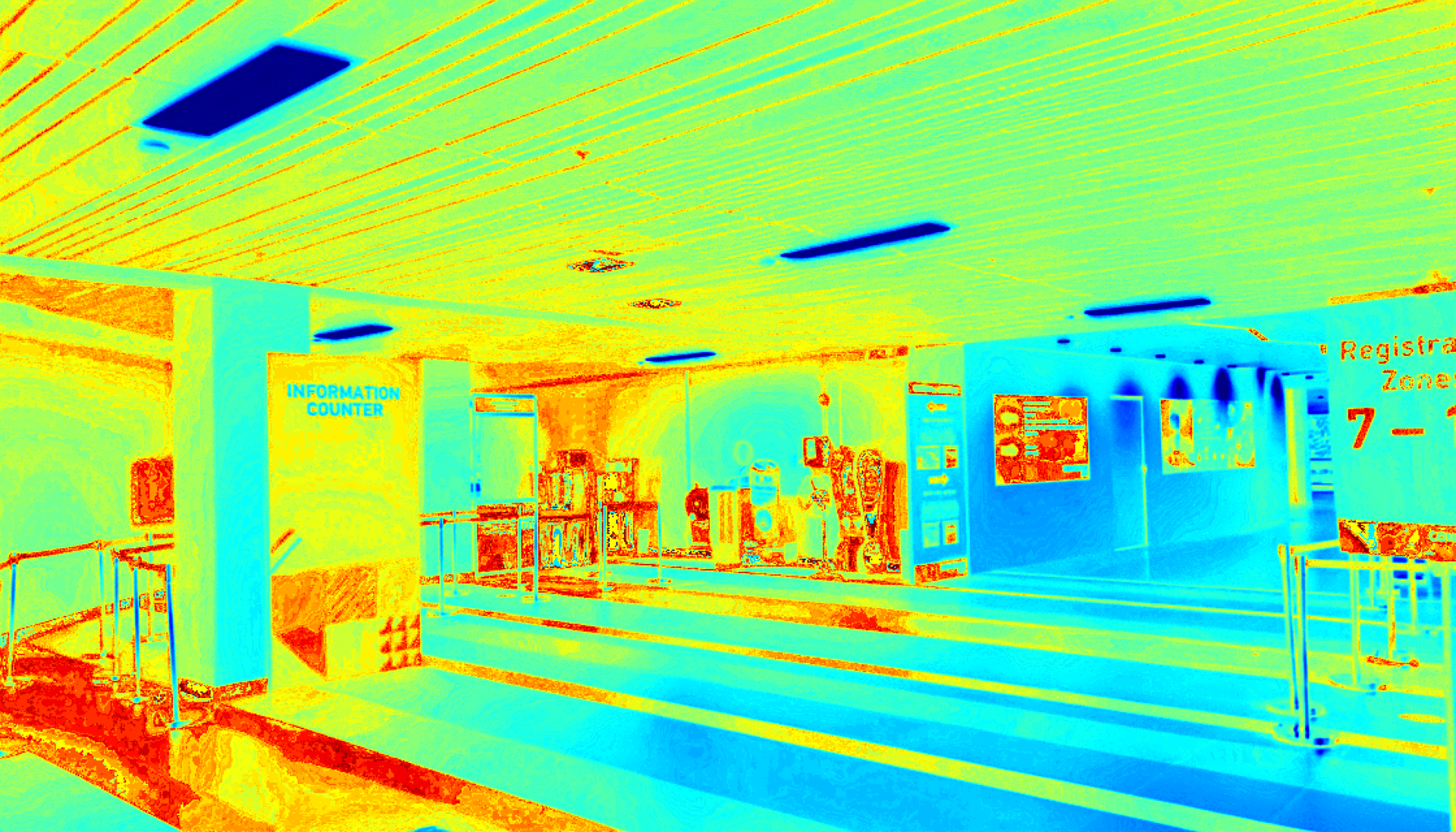}}\\
				\makebox[0.33\columnwidth][c]{(d) Auto Prediction} &
				\makebox[0.33\columnwidth][c]{(e) Ratio Map $+5\%$} &
				\makebox[0.33\columnwidth][c]{(f) Ratio Map $-5\%$}
			\end{tabular}%
		}
		\caption{\textbf{Spatial-aware illumination control via IGM.} (a) input; (d) restoration using the target luminance predicted by CI-CM in Auto Mode; (b)/(c) restorations in Interactive Mode with the predicted value increased/decreased by $5\%$; and (e)/(f) corresponding luminance ratio maps relative to (d).}
		\label{fig:light-k}
	\end{figure}

	Similarly, IGM conditions the restoration backbone on an explicit target luminance. As shown in Table~\ref{tab:abs_components}, adding IGM alone improves both restoration fidelity and perceptual quality over the baseline. To examine how this condition guides luminance restoration, we fix the input in Fig.~\ref{fig:light-k}(a) and vary only the target luminance. Panel (d) shows the restoration obtained using the automatically predicted target. Relative to this result, raising the target by 5\% yields a brighter restoration in (b), while lowering it by 5\% yields a darker one in (c). The luminance ratio maps in (e) and (f) further show that the relative change in luminance varies across the scene in response to this global adjustment. When several output brightness levels are plausible for the same input, the explicit target specifies which level the backbone should recover, helping to mitigate the intra-task mapping conflict arising from this ambiguity. Users can also adjust the target at inference to suit their brightness preferences.
	
	Finally, combining SGM and IGM yields the best performance, achieving a state-of-the-art MUSIQ score of 48.91. This demonstrates that the dual-prior mechanism works to overcome the dual bottlenecks of joint restoration and achieve optimal visual quality.

	\begin{figure}[!t] %
		\small 
		\centering
		\setlength\tabcolsep{1pt}
		\renewcommand\arraystretch{0.5} 
		\resizebox{\linewidth}{!}{%
			\begin{tabular}{ccc}
				{\includegraphics[width=0.32\columnwidth]{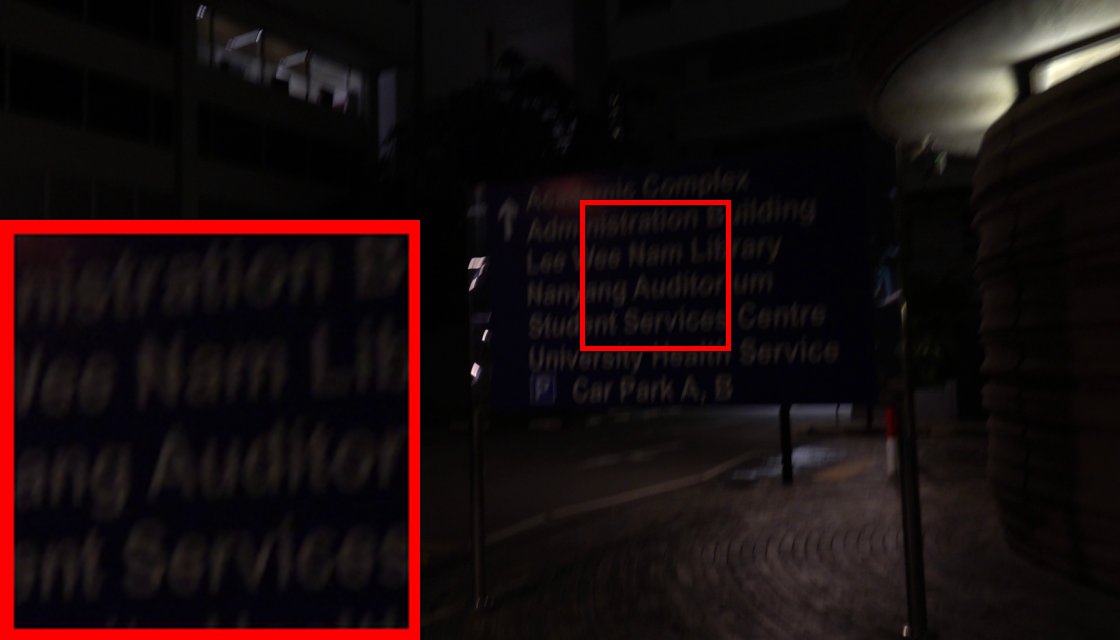}}& 
				{\includegraphics[width=0.32\columnwidth]{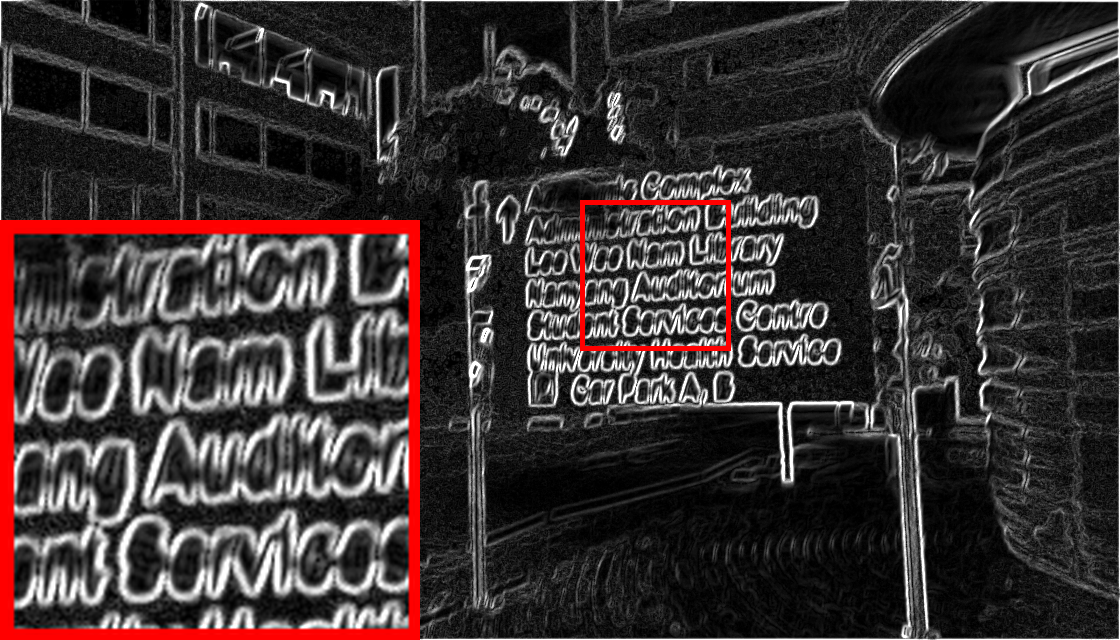}}& 
				{\includegraphics[width=0.32\columnwidth]{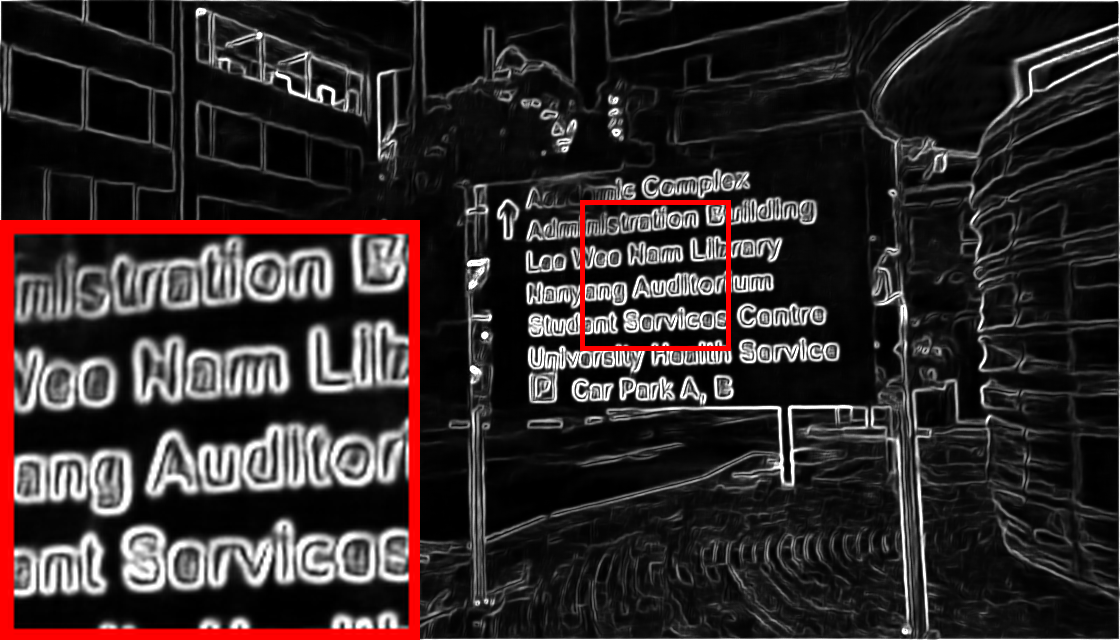}}\\
				\makebox[0.32\columnwidth][c]{(a) Input} & 
				\makebox[0.32\columnwidth][c]{(b) Before MS-SR} &
				\makebox[0.32\columnwidth][c]{(c) After MS-SR} \\
				{\includegraphics[width=0.32\columnwidth]{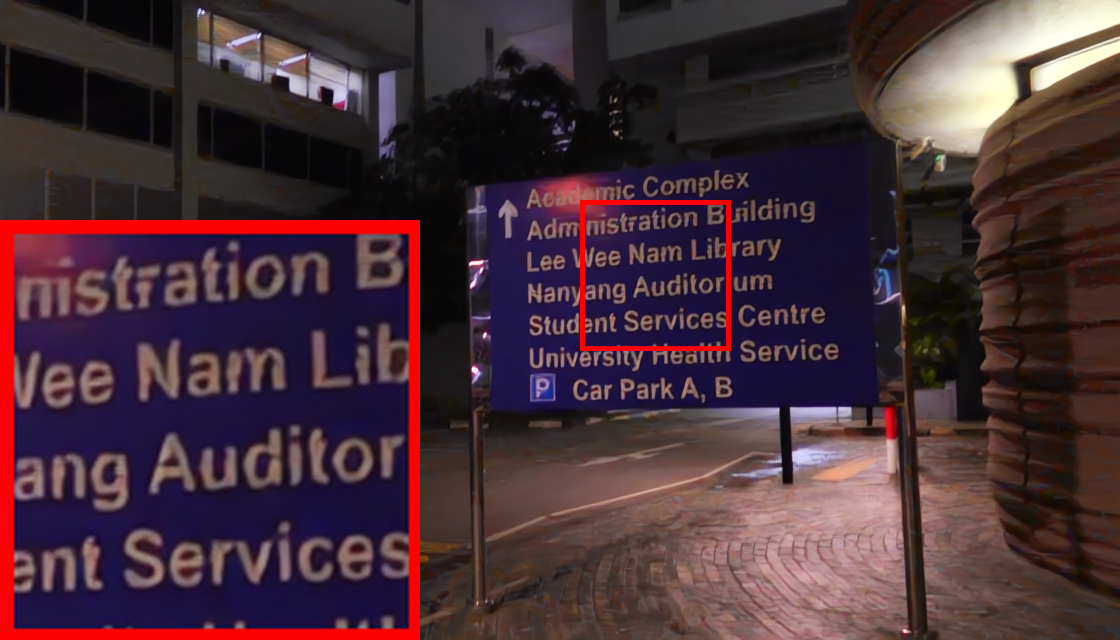}}&
				{\includegraphics[width=0.32\columnwidth]{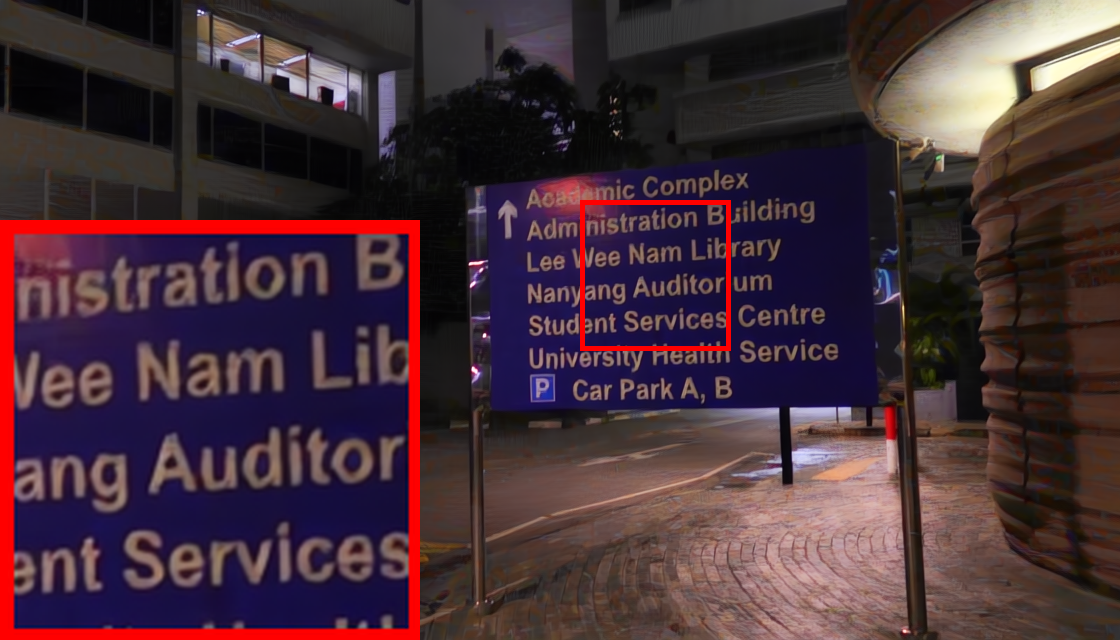}}&
				{\includegraphics[width=0.32\columnwidth]{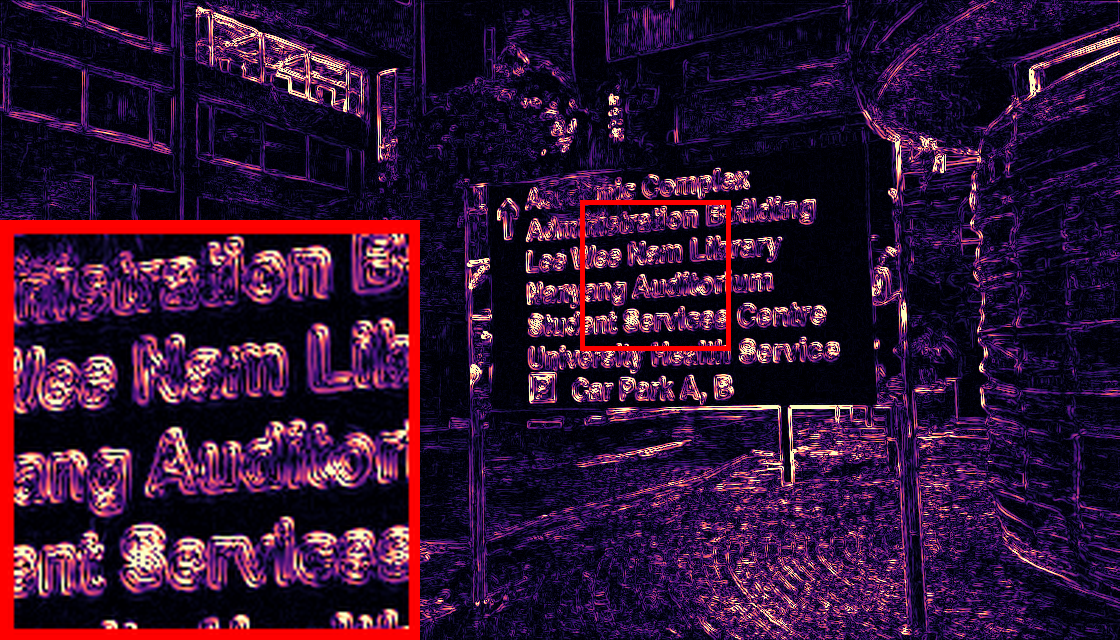}}\\
				\makebox[0.32\columnwidth][c]{(d) w/o SGM} & 
				\makebox[0.32\columnwidth][c]{(e) w/ SGM} &
				\makebox[0.32\columnwidth][c]{(f) Diff} 
			\end{tabular}%
		}
		\caption{\textbf{Structural refinement within SGM and its effect on restoration.} Top: (a) input and structural priors (b) before and (c) after refinement by MS-SR in the same model. Bottom: (d)/(e) restoration results without and with SGM, and (f) the structural residual map (Diff) between them.}
		\label{fig:edge-abs}
	\end{figure}
	
	\vspace{0.5em}\noindent{\textbf{Structural Prior Construction}}.
	Group (b) of Table~\ref{tab:abs_components} evaluates two steps in structural prior construction, namely contrast enhancement via HE within DS-SE and structural refinement via MS-SR. The \textit{w/o HE and MS-SR} configuration is identical to the IGM-only variant labeled \textit{w/o SGM} in group (a). Using this configuration as a reference, we evaluate HE alone, MS-SR alone, and both together. The full model achieves the best results across all reported metrics on both datasets, supporting the use of both contrast enhancement and structural refinement in constructing structural priors.
	
	\vspace{0.5em}\noindent{\textbf{Design Choices for Structural Guidance Formulation}}.
	Having established the benefit of structural priors, we next examine where to extract them and how to use them to guide restoration. Group (c) of Table~\ref{tab:abs_components} compares the proposed SGM design with two alternatives. (1) \textit{Output-level supervision} uses the structural information extracted by SGM only in the loss computed between the final restored image and the ground truth. (2) \textit{Bottleneck-level guidance} applies SGM to the output of the last encoder block and upsamples the resulting structural features for injection into the decoder.
	
	Both alternatives yield limited gains, with performance declining on some metrics. SGM outperforms both across all reported metrics on both datasets. These results support extracting and refining structural priors from the input image pyramid and injecting them into the decoder to guide structural reconstruction.
	
	\section{Conclusion}
	In this paper, we revisit mapping conflicts in joint low-light image enhancement and deblurring. We propose DPG-Net to address these conflicts through conflict-aware decoupling. SGM extracts and refines illumination-robust structural priors. By injecting these priors into the decoder via cross-attention, SGM prioritizes structural reconstruction and helps alleviate inter-task mapping conflicts. IGM conditions the shared backbone on a target luminance to alleviate intra-task mapping conflicts in luminance restoration. At inference, the model automatically predicts this target, which users can adjust to suit their brightness preferences. Experiments on synthetic benchmarks and real-world low-light scenes demonstrate competitive quantitative and perceptual performance. 
	
	{
		\small
		\bibliographystyle{ieeenat_fullname}
		\bibliography{Reference}
	}
	
\end{document}